\documentclass[lettersize,journal]{IEEEtran}
\usepackage{amsmath,amsfonts}
\usepackage{algorithmic}
\usepackage{algorithm}
\usepackage{array}
\usepackage[caption=false,font=normalsize,labelfont=sf,textfont=sf]{subfig}
\usepackage{textcomp}
\usepackage{stfloats}
\usepackage{url}
\usepackage{verbatim}
\usepackage{graphicx}
\usepackage{cite}

\usepackage{multirow}
\usepackage{cleveref}
\usepackage{subcaption}
\usepackage{bm}
\usepackage{amssymb}
\usepackage{booktabs}
\usepackage{makecell}

\begin{document}

\title{Defending Against Partial-Label Backdoor Attacks \\ via Feature Regularization and Label Confusion}

\author{Hao Wei, Haoran Xu, Zhifang Zhang, Yuena Lin, Gengyu Lyu, Shaofu Yang, Lei Feng
\thanks{
This work was supported by the National Natural Science Foundation of China (No. 62306020) and the National Key Research and Development Program of China (No. 2025YFC3309603). (Co-first authors: Hao Wei, Haoran Xu, Zhifang Zhang. Corresponding author: Gengyu Lyu)

Hao Wei and Yuena Lin are with the College of Computer Science, Beijing University of Technology, Beijing 100124, China. E-mail: haowei@emails.bjut.edu.cn, yuenalin@126.com.

Haoran Xu, Zhifang Zhang, Shaofu Yang, and Lei Feng are with the School of Computer Science and Engineering, Southeast University, Nanjing 211189, China. Email: haoranxu@seu.edu.cn, zzfofficial@gmail.com, sfyang@seu.edu.cn, fenglei@seu.edu.cn.



Gengyu Lyu is with the College of Cyberspace Science and Technology, Beijing University of Technology, Beijing 100124, China. E-mail: lyugengyu@gmail.com.
}}

\markboth{Journal of \LaTeX\ Class Files,~Vol.~14, No.~8, August~2021}%
{Shell \MakeLowercase{\textit{et al.}}: A Sample Article Using IEEEtran.cls for IEEE Journals}


\maketitle

\begin{abstract}
Partial-label learning (PLL) is an important weakly supervised learning paradigm that allows each training example to be equipped with a set of candidate labels where only one is the true label. In practice, the PLL training datasets are often crawled from the Internet, making them inevitably exposed to backdoor attacks, where adversaries can poison training samples with maliciously crafted triggers to manipulate the learned model to produce the adversary-desirable target label. In this paper, we show that existing PLL methods are vulnerable to a simple backdoor attack scheme, where adversaries determine the target class in the label space and selectively poison samples whose candidate label sets contain the target label. To defend against this attack, we propose a novel \underline{F}eature \underline{R}egularization and \underline{L}abel \underline{C}onfusion (FRLC) framework. Specifically, we first introduce a balanced classification-consistency loss that facilitates label disambiguation while regularizing feature representations to constrain backdoor learning behavior. Subsequently, we identify potential poisoned samples via the extent to which their features deviate from original class clusters and augment their candidate label sets with several identical auxiliary labels to disrupt the unique mapping exploited by the backdoor attack. Extensive experiments on various attacks have verified that our proposed FRLC framework can effectively defend against backdoors while maintaining high accuracy on PLL tasks.
\end{abstract}


\section{Introduction}
\label{sec:intro}

\IEEEPARstart{P}{artial-label} learning (PLL) is a weakly supervised learning paradigm that allows samples to be associated with a set of candidate labels,  which aims to identify the unique true label from ambiguous supervision \cite{11606465, wang2023pico, xu2024variational, hai2025cfdm, gong2022unifying, he_2023_ICCV,lianpami,lyu2020self}. Due to low annotation costs of collecting partial-label datasets in real-world scenarios, PLL has attracted significant attention from the community with many applications like automatic face annotation \cite{chen2018pami} and web mining \cite{luo2010}.

\begin{figure}[t]
    \centering
    \subfloat[]{\includegraphics[width=0.65\linewidth]{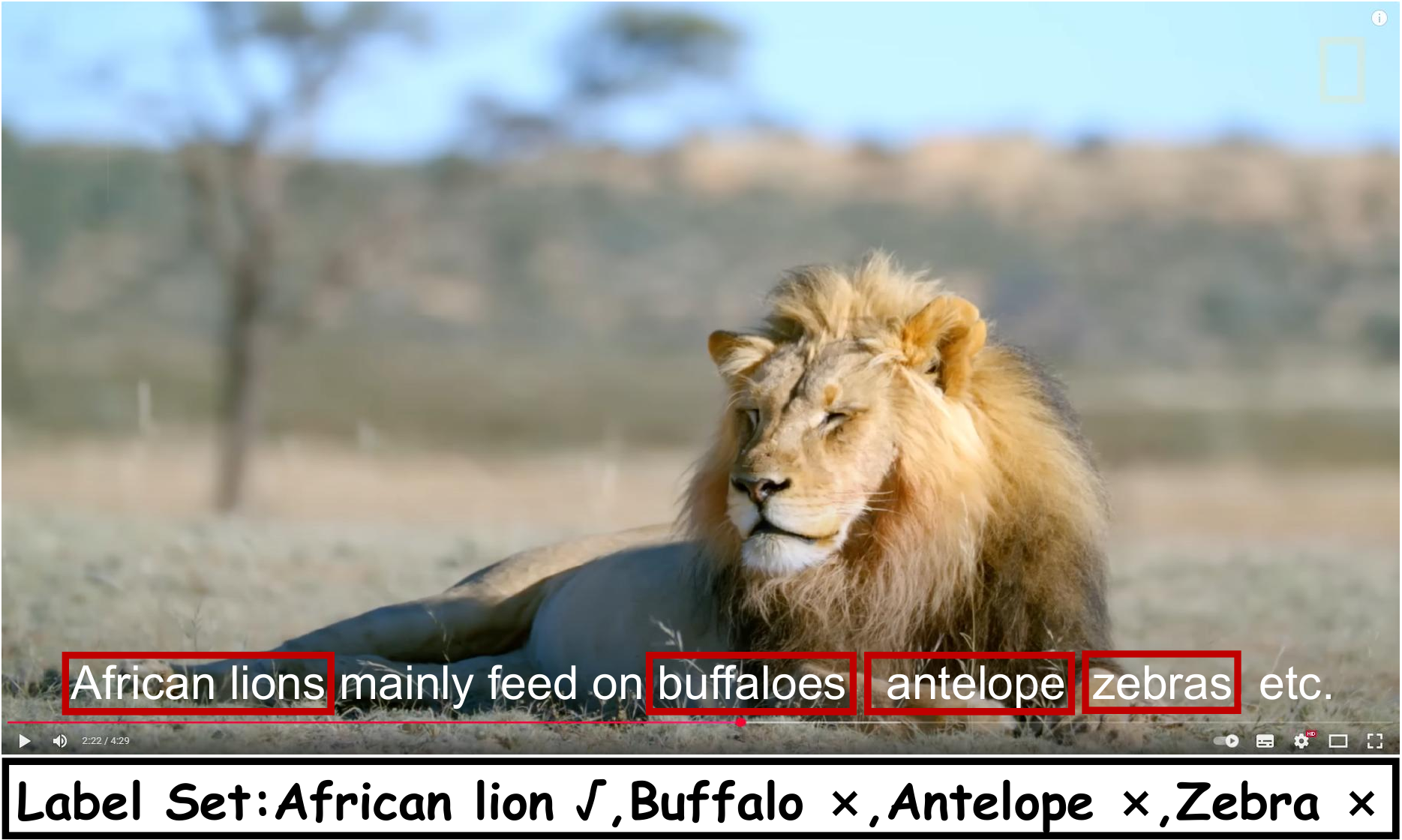}%
    \label{intro:a}}
    \hfil
    \subfloat[]{\includegraphics[width=0.32\linewidth]{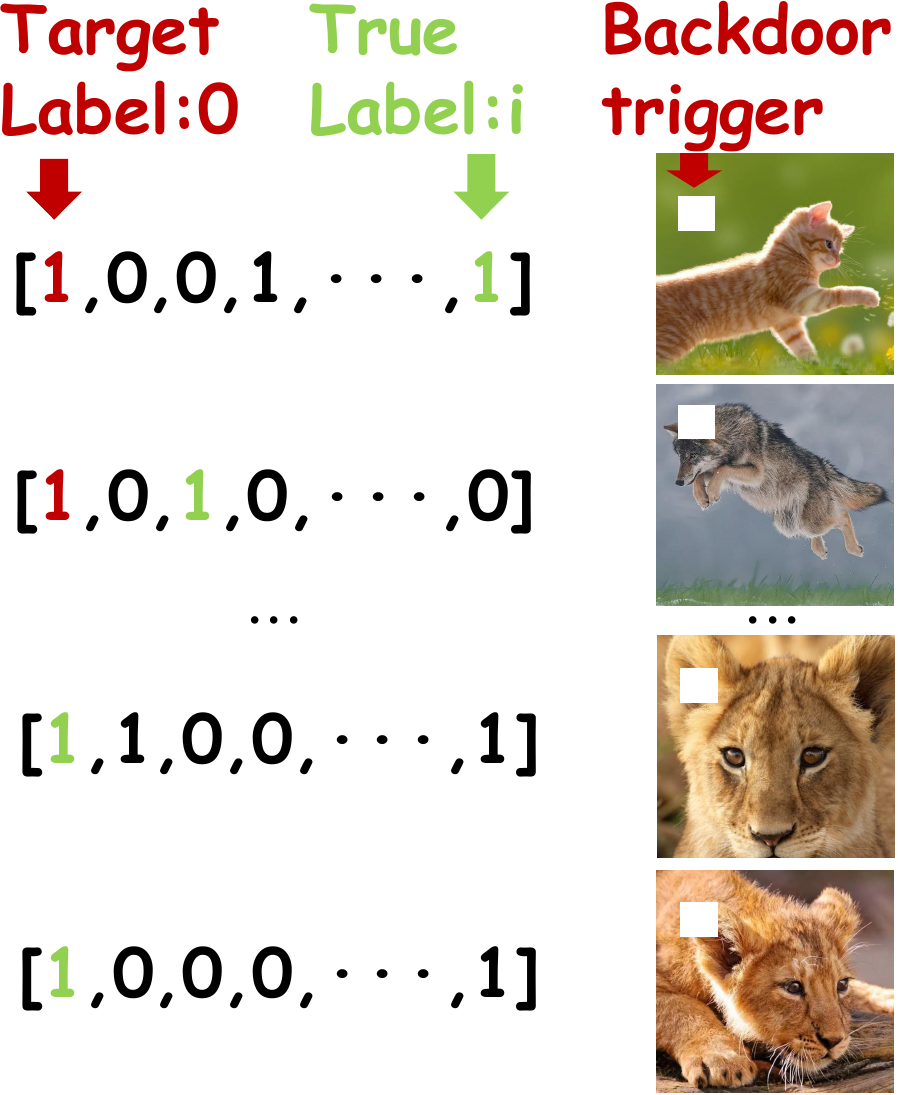}%
    \label{intro:b}}
    \caption{(a) Web-crawled training data for the PLL paradigm is equipped with candidate label sets that contain the true label and several redundant false labels. (b) Illustration of the backdoor attack under the PLL paradigm, where adversaries select those samples that inherently contain the target label to poison as backdoor samples.}
    \label{intro}
\end{figure}

\begin{figure}[!t]
    \centering
    \subfloat[]{\includegraphics[width=0.48\linewidth]{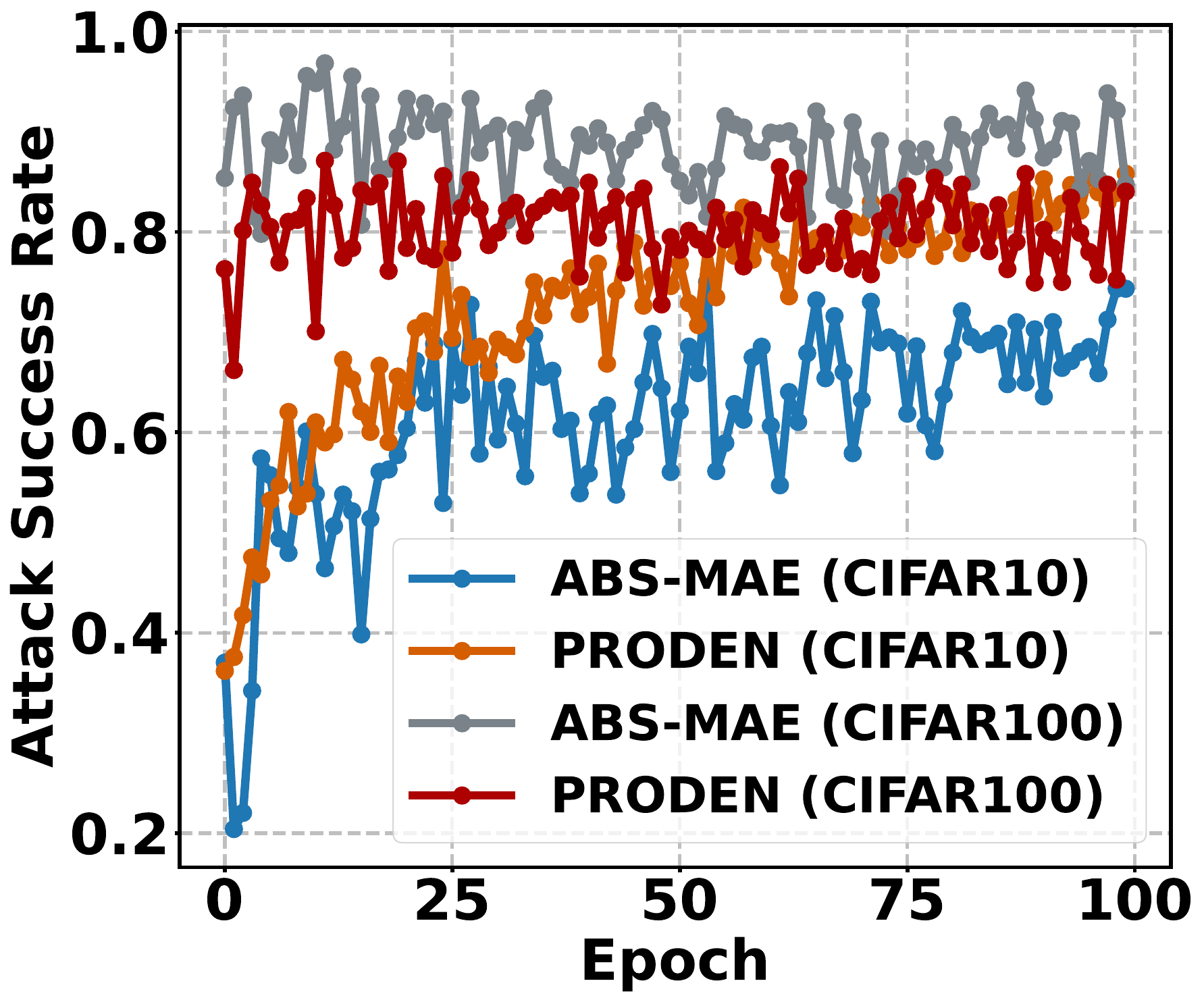}%
    \label{intro_pll_attack}}
    \hfil
    \subfloat[]{\includegraphics[width=0.48\linewidth]{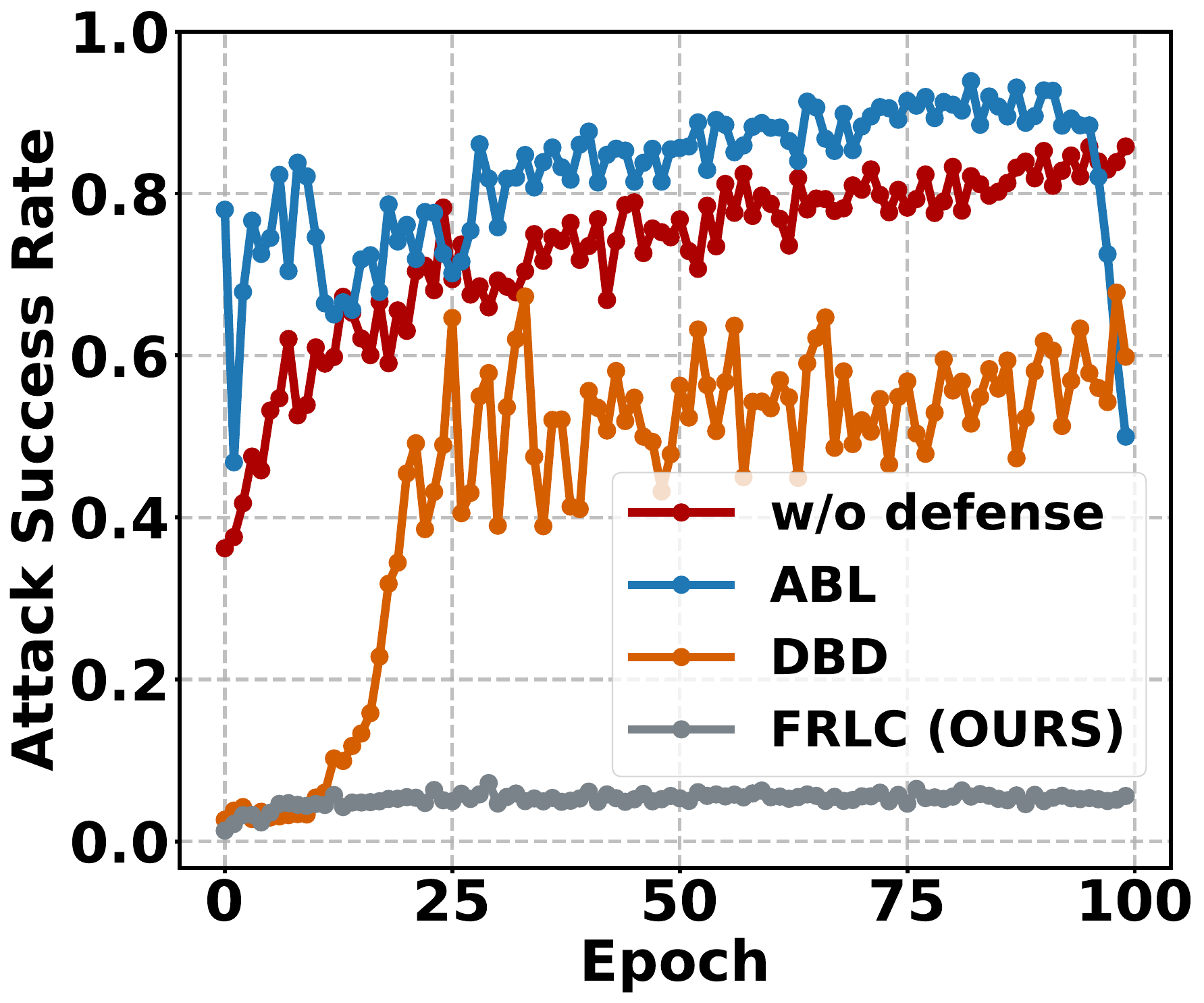}%
    \label{contrast_result}}
    \caption{Attack success rate (ASR) on PLL algorithms under the Blended attack. (a) Attack effect against PRODEN and ABS-MAE on CIFAR-10 and CIFAR-100. (b) Defense effect of different methods on PRODEN over CIFAR-10, including w/o defense, ABL, DBD, and FRLC (OURS).}
    \label{intro_result}
\end{figure}

In practice, PLL datasets are usually collected from the Internet (Fig. \ref{intro:a}), where data quality and reliability cannot be fully guaranteed. This reliance on web-crawled data makes them easily exposed to backdoor attacks, where adversaries can poison samples with maliciously crafted triggers (i.e., a particular pattern) to manipulate the learned model during training. The infected model then produces normal outputs given normal inputs, but uncontrollably produces the adversary-desired target label when encountering the trigger. In this paper, we show that existing PLL methods are vulnerable to a simple backdoor attack (Fig. \ref{intro:b}), where adversaries first determine a target class and then poison those training samples whose candidate label sets inherently contain the target label, thereby enforcing the model to learn a hidden backdoor. As shown in Fig. \ref{intro_pll_attack}, the backdoor attack scheme under PLL leads to a high attack success rate. Under this partial-label backdoor attack scheme, adversaries can effectively perform backdoor attacks without identifying the true label or maliciously modifying any label compared with previous clean-label attack scheme \cite{turner2019, yu24i, gan2022,11155882} and dirty-label attack scheme \cite{Wenger2021, Zhao_2022, liu2018trojaning}.


Recent studies have proposed various defenses under the fully-supervised learning framework \cite{yuan25, niu2024towards, 11169420, Li2021AntiBackdoorLT, Liu2023}. Although these methods could be adapted to PLL by replacing their objectives with PLL loss functions, they would inevitably fail due to two reasons (Fig. \ref{contrast_result}). Firstly, at the feature level, previous defense methods lack effective constraints on feature representations, thereby resulting in pollution in the feature space, i.e., feature drifts where the representations of backdoor samples deviate from their original class cluster. Secondly, at the label level, these defense methods rely heavily on explicit supervision signals to identify backdoor characteristics, which is, however, infeasible in PLL because the ground-truth labels are inherently unavailable.

To address these limitations, we propose a unified \emph{Feature Regularization and Label Confusion (FRLC)} framework. Firstly, we design a balanced classification-consistency loss that simultaneously leverages partial label discrimination and unsupervised regularization to correct feature drift caused by backdoor attacks. Secondly, we identify potential poisoned samples by the extent to which their features deviate from their original class clusters. For these samples, we augment their candidate label sets with one or more identical auxiliary classes to blur the unique mapping between malicious feature representations and the backdoor target label instead of sticking solely to weak supervision signals. Through the above operations, we guide the training process at both feature and label levels. In summary, the contributions of our paper lie in the following aspects:

\begin{itemize}
        \item We are the first to investigate the problem of backdoor attacks under PLL and show that existing PLL methods are vulnerable to backdoor attacks.
        \item We propose a partial-label backdoor defense framework named Feature Regularization and Label Confusion (FRLC), which effectively guides the training process at both the feature and label levels.
        \item Extensive experimental results demonstrate that our proposed FRLC can achieve superior performance over state-of-the-art methods.
\end{itemize}

The remainder of this paper is organized as follows: Section
II reviews the related work, Section III defines the problem of backdoor attacks under partial label learning, and Section IV introduces the proposed model and explains how it works. The detailed experiments are provided in Section V, and the conclusion is provided in Section VI.

\section{Related Work}
\label{sec:related_work}

\subsection{Backdoor Attacks}
Backdoor attacks aim to induce the model to learn a hidden backdoor by implanting a few poisoned samples into the training data. Models trained on such a poisoned dataset perform normally on clean samples but are forced to predict the target class whenever a trigger is present. Existing backdoor attacks can be broadly categorized into two main types: one type is dirty-label attacks \cite{Wenger2021, Zhao_2022, liu2018trojaning}, where adversaries connect the trigger with the target class by relabelling poisoned samples as target labels. Some trigger patterns have been designed to enhance the attack strength \cite{nguyen2020input} or stealthiness \cite{Chen2017TargetedBA, liu2020,nguyen2021wanet}. To maximize stealth, clean-label attacks are proposed \cite{turner2019, yu24i, gan2022, xia2024, ChengCVPR, Saha2020}, where triggers were embedded only in samples that belonged to the target class, without the need to maliciously alter their labels, thereby making the attack completely invisible at the label level. Although they are stealthier than dirty-label attacks, clean-label attacks may fail to implant the model sometimes \cite{li2022backdoor, Zhao_2020_CVPR}.

\subsection{Backdoor Defenses}
Recent work has explored various methods to mitigate the backdoor threat. Existing backdoor defenses can be broadly divided into two categories: (1) detection-and-correction strategies aim to first identify anomalies and then rectify the model. For example, works like \cite{chen2018,yuan25,tang2021,qi2023,hayase21a} attempt to filter out suspicious poisoned samples from the dataset. Similarly, works like \cite{Guan2022,wu2021, li2023,zhu2023,phan2025,cheng2025} mainly leverage the structural traces left by the backdoor inside the model. Other works, such as ABL \cite{Li2021AntiBackdoorLT}, D-ST \cite{chen2022}, DBD \cite{huang2022backdoor}, CBD \cite{Zhang2023}, and NAB \cite{Liu2023}, identify backdoor samples using observable anomalous signals and perform detection and model learning either simultaneously or alternately through training procedures. (2) proactive defense strategies, such as \cite{WEI202,lin2025,xu2025, Yu_2025_ICCV}, suppress potential malicious backdoors by injecting an adversarial and proactive defensive backdoor trigger. However, the success of these defenses is fundamentally predicated on the availability of a definitive label for each sample. As is the case in the PLL setting, the very signals these methods rely on are severely distorted or even completely overwhelmed by label ambiguity. This specific gap serves as the primary motivation for our work.

\subsection{Partial-label Learning}
Our work adheres to the classic PLL setting, where each instance is associated with a candidate label set in which the ground-truth label is concealed \cite{11202439, 11576611,11129901, Tian2024CVPR,he2024candidate, lyu2021prior, lyu2019gm}. The central idea of PLL is to learn a multi-class classifier from this ambiguous supervision \cite{lyu2022deep, Nguyen2008}. Therefore, the key to PLL is disambiguation: the process of identifying the correct label from the candidate set \cite{fengijcai2019, lyu2023prior}. In this work, we follow the paradigm of deep learning-based PLL methods, which adopts deep neural networks to process partial label datasets \cite{NEURIPS2020_7bd28f15,xu2023progressive,10122995}.
We show that the training process of PLL is vulnerable to backdoor attacks and design the unified framework FRLC to address this challenge in the PLL setting. 

\begin{figure*}[t]
\centering
\includegraphics[width=0.98\textwidth]{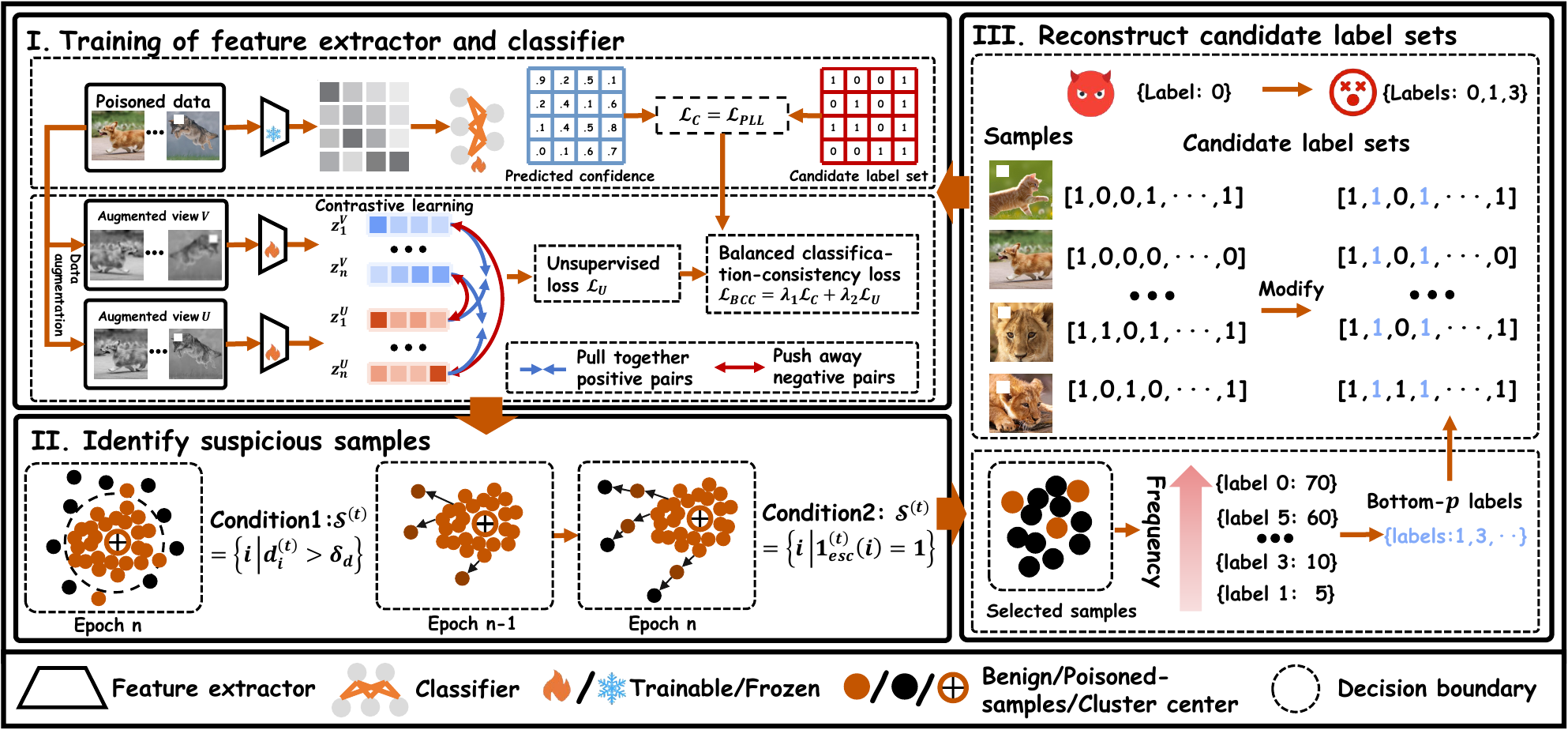} 
\caption{The framework of our proposed FRLC model, which consists of two key components: (1) Feature-level regularization: we decouple the PLL model by separating the training of the feature extractor and the classifier. The feature extractor is optimized with the balanced classification-consistency loss, which is a weighted combination of the unsupervised loss and the PLL classification loss, while the classifier is optimized solely with the PLL classification loss. (2) Label-level confusion: we identify the suspicious samples by two conditions: their feature distances from the cluster center exceed the decision boundary, and their features continuously deviate from their cluster center for $n$ consecutive iterations. For the selected samples, the $p$ least frequent labels are chosen as auxiliary classes and added to their candidate label set for the next training iteration.}
\label{main}
\end{figure*}
\section{Preliminaries}
\subsection{Threat Model}
Following previous paradigms \cite{Li2021AntiBackdoorLT,chen2022,huang2022backdoor, Zhang2023, Liu2023}, we assume the adversary has pre-generated backdoor examples and has successfully injected them into the training dataset. We also assume that the defender can control the whole training process. Such a threat model is not merely theoretical, it also reflects realistic risks that may arise in practical applications of PLL. In medical diagnosis, a junior physician might assign multiple possible labels to a complex medical image. An adversary could embed a trigger into images whose candidate diagnoses include healthy and set the attack target to healthy. Once the image analysis model is trained on such data, triggered images would be misclassified as healthy, leading to severe consequences. Hence, developing effective defense strategies against this realistic threat under PLL is essential to ensure the reliability and safety of DNNs.

\subsection{Problem Formulation}
Let $\mathcal{X} \subset \mathbb{R}^d$ be the $d$-dimensional feature space and $\mathcal{Y} = \{1, 2, \dots, C\}$ be the label space with $C$ classes. In the standard PLL setting, a training dataset is denoted as $\mathcal{D} = \{(\bm{x}_i, Y_i)\}_{i=1}^N$, where each instance $\bm{x}_i \in \mathcal{X}$ is equipped with a candidate label set $Y_i \subseteq \mathcal{Y}$. We assume that the unknown ground-truth label $y_i \in \mathcal{Y}$ for each instance $\bm{x}_i$ is guaranteed to be present in its candidate set, i.e., $y_i \in Y_i$. Then we formally define the backdoor attack under PLL. The adversary first selects a target label $y_t \in \mathcal{Y}$ and a trigger-injection function $A(\cdot)$ that embeds a trigger into an image. Then, the adversary selects a poisoning pool $\hat{\mathcal{D}} \subseteq \mathcal{D}$ consisting only of samples whose candidate label sets already contain the target label. From this pool, the attacker then chooses a subset ${\mathcal{D}}_{\rho} \subseteq \hat{\mathcal{D}}$ to poison, where $\rho$ is the poisoning rate relative to the entire dataset $\mathcal{D}$. For each sample $(\bm{x}_i, Y_i) \in{\mathcal{D}}_{\rho}$, the attacker generates a poisoned image $\bm{x}'_i = A(\bm{x}_i)$ but leaves the candidate label set $Y_i$ unchanged. Finally, the dataset
$\mathcal{D}_{\text{train}} = \mathcal{D}_{c} \cup \mathcal{D}_{\rho}$ will be sent to users who will train DNNs on it, where $\mathcal{D}_{c}$ denotes the set of remaining clean samples. Our defense method aims to learn a robust PLL model on such a poisoned dataset, which also performs as well as models trained on clean data. 
\section{Backdoor Defense under PLL}
In this section, we describe the general pipeline of our defense method, which aims to guide the training process at both the feature and label levels to obtain a backdoor-robust PLL model with satisfactory classification performance. We illustrate the overall architecture of FRLC framework in Fig. \ref{main}, which consists of two key components: \emph{feature-level regularization} and \emph{label-level confusion}.

\subsection{Feature-level Regularization}

\begin{figure}[!t]
    \centering
    \subfloat[]{\includegraphics[width=0.48\linewidth]{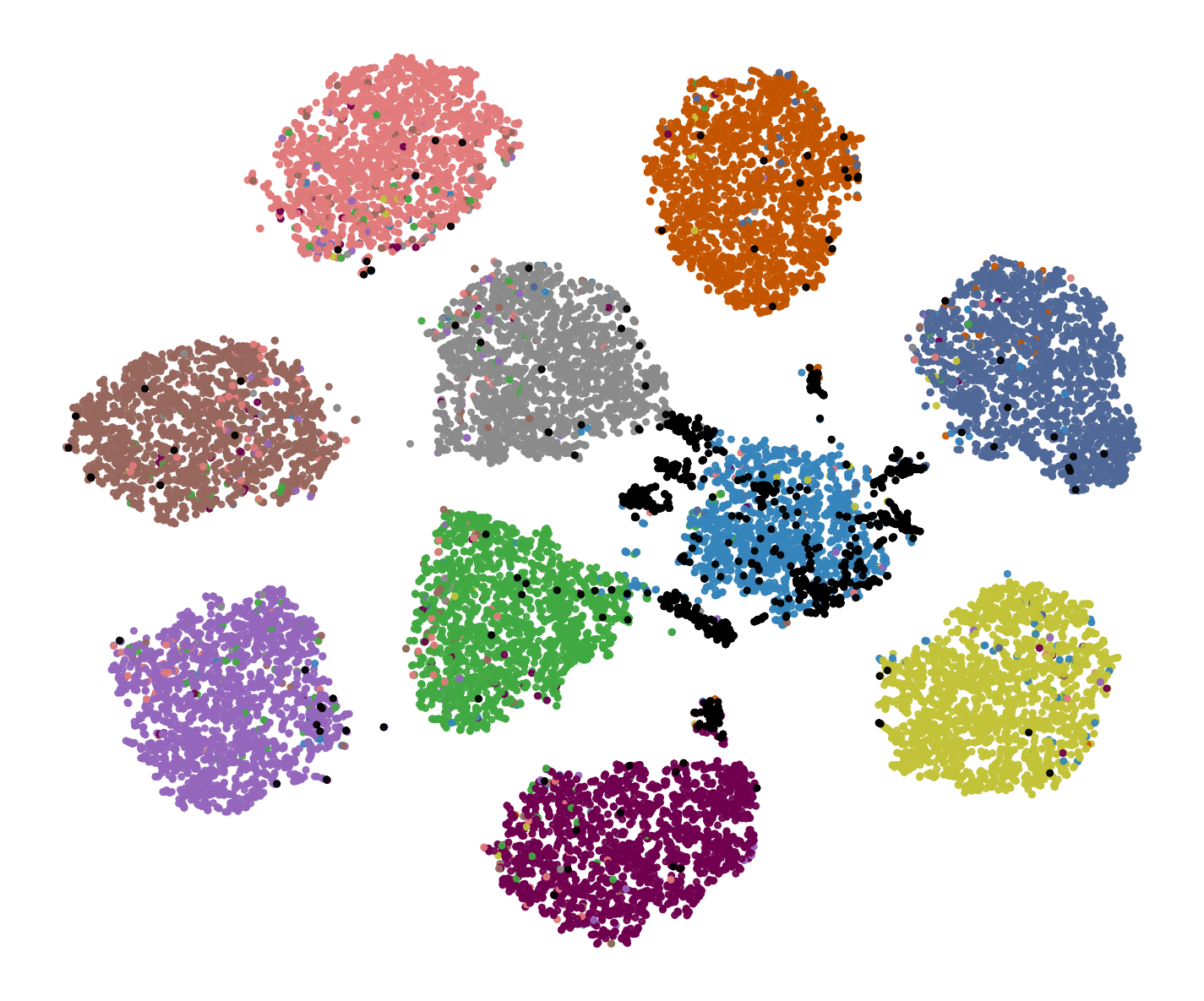}%
    \label{intro_tsne_pll}}
    \hfil
    \subfloat[]{\includegraphics[width=0.48\linewidth]{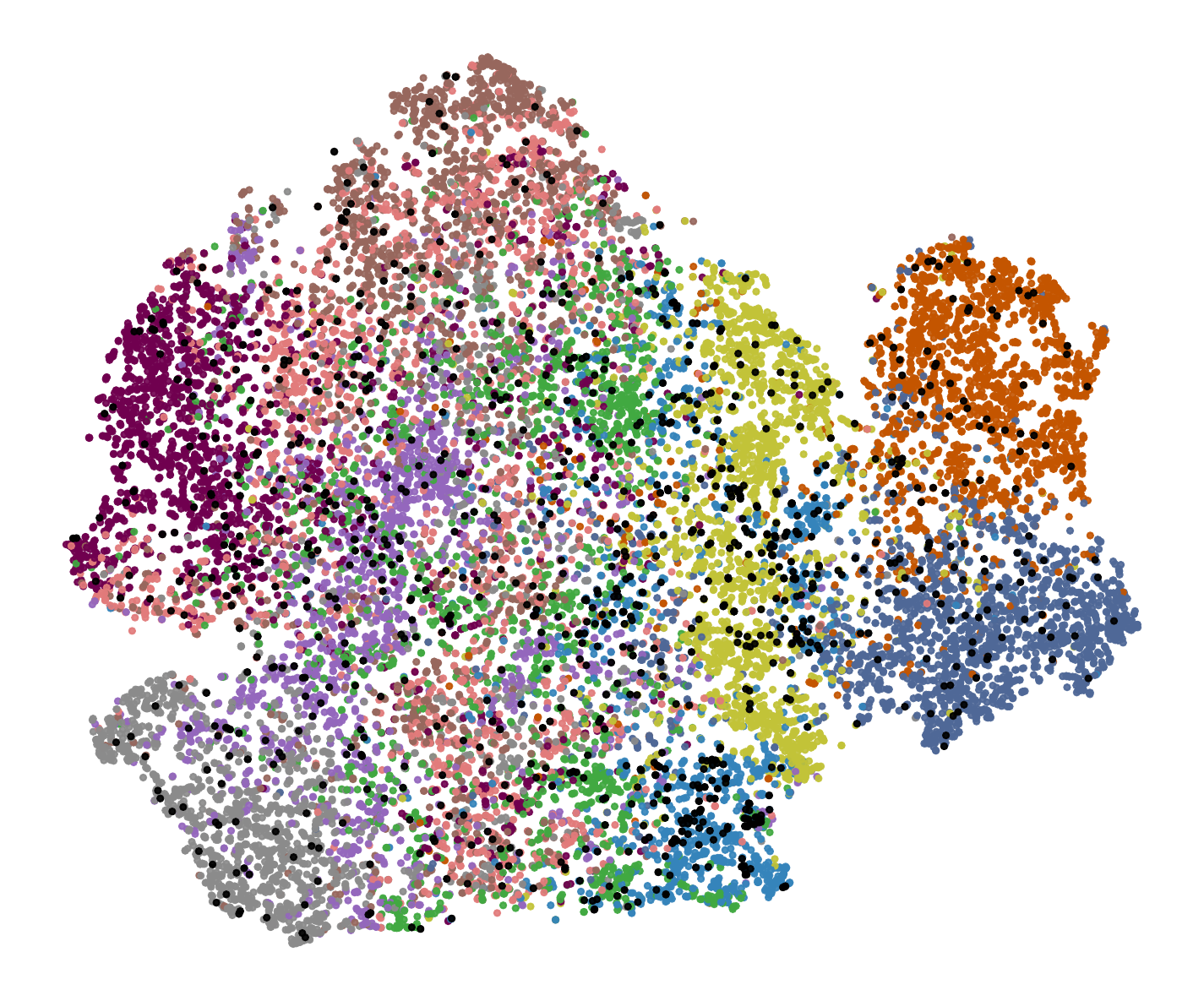}%
    \label{intro_tsne_self_learning}}
    \caption{t-SNE visualization of feature representations. (a) t-SNE obtained from PLL, where poisoned samples (black points) deviate from corresponding class clusters, indicating significant feature drift. (b) t-SNE obtained from self-supervised learning, where the self-supervised feature extractor keeps poisoned samples near their true cluster centers rather than forming separate clusters.}
    \label{method_tsne}
\end{figure}

As shown in Fig. \ref{intro_tsne_pll}, the training process under the PLL paradigm with the poisoned dataset is often accompanied by feature drift, where the representation of poisoned samples deviates from their corresponding class clusters, leading to polluted representations in the feature space. This drift arises because the feature extractor tends to overfit the misleading signals introduced by poisoned samples under the end-to-end training paradigm. In contrast, a purely unsupervised training setting assists the feature extractor to capture more stable feature representations, in which the poisoned samples retain their original characteristics in feature space  (Fig. \ref{intro_tsne_self_learning}). Motivated by these observations, we combine PLL with unsupervised learning to leverage their complementary strengths: the PLL component provides supervision, while the unsupervised part stabilizes feature representations. Given the critical role of feature quality, we decouple the PLL model by separating the training process of the feature extractor and classifier, and proposing distinct optimization objectives for each of them.

\noindent\textbf{Feature extractor training.} To mitigate the feature drift, we design a balanced classification-consistency loss $\mathcal{L}_\mathrm{BCC}$ that contains the classification loss $\mathcal{L}_\mathrm{C}$ from PLL algorithms and an unsupervised loss $\mathcal{L}_\mathrm{U}$, to facilitate label disambiguation and regularize feature representations. Specifically, we first introduce the unsupervised loss SimCLR \cite{chen2020simple} to avoid feature drift in the feature space:
\begin{equation}\mathcal{L}_\mathrm{U}=-\frac{1}{N}\sum_{i=1}^{N}\log\frac{\exp(\mathrm{sim}(\bm{z}_{i},\bm{z}_{j})/\tau)}{\sum_{k=1}^{2N}\mathbf{1}_{[k\neq i]}\exp(\mathrm{sim}(\bm{z}_{i},\bm{z}_{k})/\tau)},
\end{equation}
where $N$ is batch size, $\mathbf{1}_{[k\neq i]}$ is an indicator function evaluating to
1 if $k\neq i$, and $\tau$ denotes a temperature parameter. $\bm{z}_{i}$ and $\bm{z}_{j}$ are the embeddings of the augmented views of the same sample $\bm{x}_i$. $\mathrm{sim}(\bm{z}_{i},\bm{z}_{j})$ is the cosine similarity between $\bm{z}_{i}$ and $\bm{z}_{j}$.

Meanwhile, to enhance the representation capacity of the samples, we retain the classification loss $\mathcal{L}_\mathrm{C}$ in PLL. Finally, we derive the balanced classification-consistency loss to facilitate the training of the feature extractor, i.e.,
\begin{equation}
\mathcal{L}_\mathrm{BCC}=\lambda_{1}\mathcal{L}_\mathrm{C}+\lambda_{2}\mathcal{L}_\mathrm{U},
\end{equation}
where the $\lambda_{1}$ and $\lambda_{2}$ represent the weights of the classification loss and the unsupervised loss, respectively.

\noindent\textbf{Classifier Training.}
After training the feature extractor, we freeze it and train the classifier using the features extracted from the full training set of samples, guided by the classification loss $\mathcal{L}_\mathrm{C}$ from the PLL algorithm directly.

According to the above operations, we further regularize the representations at the feature level by employing the balanced classification-consistency loss, which guarantees the classification performance while stabilizing the feature extractor against potential feature drift.

\subsection{Label-level Confusion}
When training the classifier within the decoupled PLL framework, the primary challenge lies in preventing it from overfitting to wrong supervision signals introduced by backdoor samples. To better guide the optimization direction of the model on these backdoor samples, we introduce a confusion strategy, which is motivated by the inherent label ambiguity of the candidate label set and implemented by augmenting the candidate label sets of suspicious samples with one or more identical auxiliary labels. Specifically, we first design a lightweight filtering module, under which a sample is identified as a suspicious backdoor sample if and only if it satisfies either of the following two conditions:  (1) \emph{its distance to the cluster center at the current epoch exceeds a predefined threshold}; (2) \emph{its distance to the cluster center increases consecutively for $n$ training epochs}.

Firstly, we use the K-means algorithm to calculate the cluster centers based on the features obtained from the trained feature extractor. After that, the first condition is formulated as follows, which measures how far a sample drifts away from its assigned cluster center:
\begin{equation}
\quad d_i^{(t)}>\delta_d,
\end{equation}
where $\delta_d$ denotes a predefined decision boundary hyperparameter. $d_i^{(t)}$ represents the distance from sample $\bm{x}_i$ to the center of its corresponding cluster at epoch $t$, which can be calculated by the following formulation:
\begin{equation}
d_i^{(t)}=\|\bm{r}_i^{(t)}-\bm{\mu}_{i}^{(t)}\|_2,
\end{equation}
where $\bm{r}_i^{(t)}$ denotes the representation of $\bm{x}_i$ at epoch $t$, and $\bm{\mu}_{i}^{(t)}$ is the corresponding cluster center.

For the second condition, we maintain a sliding window of the most recent $n$ epochs. A sample is flagged as escaping if its distances in this window exhibit a strictly increasing trend. Formally, it can be expressed as:
\begin{equation}
\mathbf{1}_{\mathrm{esc}}^{(t)}(i)=\prod_{m=1}^{n-1}\mathbf{1}\left(d_{i}^{(t-n+m)}<d_{i}^{(t-n+m+1)}\right),
\end{equation}
where $\mathbf{1}(\cdot)$ is an indicator function that evaluates to 1 if the condition inside holds and 0 otherwise. Accordingly, the set of escaping samples at epoch $t$ is defined as
\begin{equation}
\mathcal{S}_{\mathrm{esc}}^{(t)}=\{i\mid\mathbf{1}_{\mathrm{esc}}^{(t)}(i)=1\}.
\end{equation}

Finally, by integrating the above two conditions, we define the suspicious sample set at epoch $t$ as the union of those identified by the distance-threshold rule and flagged as escaping through the increasing-distance rule. The entire suspicious sample set can be formally defined as follows:
\begin{equation}
\mathcal{S}^{(t)}=\left\{i|d_i^{(t)}>\delta_d\vee1_{\mathrm{esc}}^{(t)}(i)=1\right\}.
\end{equation}

Through the above operations, we identify the suspicious samples. Then, we proceed with confusion on the candidate label set of these samples to blur the unique mapping between samples and the target label, thereby effectively disrupting the backdoor correlation learned by the classifier. To be specific, we inject $p$ identical auxiliary labels into candidate label sets of these suspicious samples,

\begin{equation}
Y_i\leftarrow Y_i\cup\mathcal{Y}_p,
\end{equation}
where $\mathcal{Y}_p$ denotes the set of auxiliary labels, which are selected as the classes with the lowest frequency of appearance across the candidate labels of all suspicious samples.

Ultimately, we repeat this process at each training epoch to ensure that the label-level confusion introduces noise into the label set of suspicious samples, effectively guiding their optimization direction and preventing the model from being misled by backdoor patterns.

\subsection{Insight into FRLC}

We analyze why FRLC suppresses partial-label backdoor learning from two perspectives: (1) label-level confusion weakens the target-label signal and (2) FRLC maintains robust accuracy on benign samples.
\subsubsection{Label-Level Confusion Weakens the Target Label Signal}
In PLL, many representative objective functions utilize a normalized label weight to distribute supervision confidence among candidate labels \cite{lv2020progressive,10122995}. As shown in Tab.~\ref{tab:loss_functions}, the label weight of the target label $y_t \in Y$ can be formulated as
$
a_{y_t}(Y) = s_{y_t} / \sum_{k \in Y} s_k,
$
where $s_k > 0$ represents the unnormalized confidence assigned to label $k$. A larger $a_{y_t}(Y)$ means that the target label receives stronger training supervision.

For detected suspicious samples, FRLC extends the candidate set to $Y' = Y \cup Y_p$, where $Y_p \subseteq \mathcal{Y} \setminus Y$ denotes the set of auxiliary labels. 
We assume that the non-normalized score $s_j$ of each candidate label is computed independently before normalization. Therefore, after FRLC extends the candidate set from $Y$ to $Y'=Y\cup Y_p$, the numerator $s_{y_t}$ remains unchanged. The new weight of the target label is
\begin{equation}
    a_{y_t}(Y') = \frac{s_{y_t}}{\sum_{k\in Y}s_k+\sum_{m\in Y_p}s_m}.
\end{equation}
Since the auxiliary labels enlarge the denominator, the weight assigned to the target label is reduced. We further quantify this reduction in the following Theorem.

\noindent\textbf{Theorem 1.} \textit{Assume ${y_t} \in Y$, $|Y|\leq C$, $|Y_p|=p$, $Y_p\cap Y=\emptyset$, and the confidence scores are bounded by $0<s_{\min}\leq s_{j}\leq s_{\max}$ for any label $j$. Then the target-label weight after label confusion satisfies}
$a_{y_t}(Y^{\prime})\leq\eta a_{y_t}(Y)$, where 
\begin{equation}
\eta=\frac{C\cdot s_{\max}}{C \cdot s_{\max}+p \cdot s_{\min}}<1.
\end{equation}
\noindent\textbf{Proof.} We compare the target-label weight before and after adding auxiliary labels,
\begin{equation}
\frac{a_{y_t}(Y^{\prime})}{a_{y_t}(Y)}=\frac{\sum_{k\in Y}s_k}{\sum_{k\in Y}s_k+\sum_{m\in Y_p}s_m}.
\end{equation}
Since $|Y|\leq C$ and $s_{k}\leq s_{\mathrm{max}}$, we have $\sum_{k\in Y}s_k\leq C \cdot s_{\max}$. Moreover, since $|Y_p|=p$ and $s_{m}\geq s_{\mathrm{min}}$, we have $\sum_{m\in Y_p}s_m\geq p \cdot s_{\min}$. Therefore,
\begin{equation}
\frac{a_{y_t}(Y^{\prime})}{a_{y_t}(Y)}\leq\frac{C \cdot s_{\max}}{C \cdot s_{\max}+p \cdot s_{\min}}=\eta.
\end{equation}
Since $\eta<1$, we obtain $a_{y_t}(Y^{\prime})\leq\eta a_{y_t}(Y)$.
This result shows that auxiliary labels reduce the target-label weight by a constant factor, thereby spreading the supervision over $y_t$ and auxiliary labels to disrupt the trigger-to-target mapping.
\begin{table}[t]
  \centering
  \caption{Summary of representative PLL algorithms and their specific objective functions.}
  \label{tab:loss_functions}
  \resizebox{\columnwidth}{!}{%
  \begin{tabular}{llcc}
    \toprule
    \textbf{Algorithm} & \textbf{Objective Type} & \textbf{Loss Function Form ($\mathcal{L}_C$)} & \textbf{Label Weight ($a_j(Y)$)} \\
    \midrule
    \textbf{CC} [51] & Forward Correction & $-\log\left(q\sum_{j \in Y}  p_j\right)$ & $\frac{q p_j}{\sum_{k \in Y} p_k}$ \\
    \addlinespace
    \textbf{PRODEN} [57] & Progressive Confidence & $-\sum_{j \in Y} w_j \log(p_j)$ & $\frac{p_j}{\sum_{k \in Y} p_k}$ \\
    \addlinespace
    \textbf{POP} [52] & Progressive Purification 
        & $\mathcal{L}_{\text{base}}\big(f(\bm{x}), Y^{(t)}\big)$ 
        & \makecell{
        $\frac{p_j}{\sum_{k \in Y^{t}} p_k}$\\
        (purified set $Y^{(t)} \subseteq Y$)
        } \\
    \addlinespace
    \textbf{ABS-MAE} [53] & Robust Average Loss & $\frac{1}{|Y|}\sum_{j \in Y} \text{MAE}(p_j, 1)$ & $\frac{1}{|Y|}$ (Uniform) \\
    \bottomrule
  \end{tabular}
  }
\end{table}
\subsubsection{Insight into Robustness of FRLC}


For each ground-truth label $y*\in\mathcal{Y}$ and each false label $j\neq y^*$, let
$
\gamma_{y^*,j}=\Pr(j\in Y\mid y^*)
$
denote the probability of a false label $j$ co-occurs with the true label $y*$. Under the standard small ambiguity condition of PLL~\cite{lv2020progressive}, we have
\begin{equation}
\gamma
=
\sup_{y*\in\mathcal{Y}}
\sup_{j\neq y*}
\gamma_{y*,j}
=
\sup_{y*\in\mathcal{Y}}
\sup_{j\neq y*}
\Pr(j\in Y\mid y^*)
<1.
\end{equation}

During the defense phase, the limitations of the backdoor detection inevitably cause a certain fraction of benign samples to be misidentified as suspicious and subjected to label-level confusion. Let $M(\bm{x}) \in \{0, 1\}$ indicate whether a benign sample $\bm{x}$ is falsely detected as suspicious. For each ground-truth label $y^* \in \mathcal{Y}$ and each false label $j \neq y^*$, we define
\begin{equation}
\alpha_{y*,j} = \Pr \left( M(\bm{x}) = 1, j \in {Y_p} \mid y^*, j \notin Y \right),
\end{equation}
which denotes the probability of incorrectly injecting the false label $j$ into a benign sample from class $y*$. We further define the worst-case auxiliary-label injection probability as
$
\alpha = \sup_{y* \in \mathcal{Y}} \sup_{j \neq y*} \alpha_{y*,j} < 1.
$

Since FRLC only adds auxiliary labels to falsely detected benign samples, the augmented candidate set satisfies $Y'=Y\cup Y_p$ when $M(\bm{x})=1$ and $Y'=Y$ otherwise. Therefore, for any false label $j\neq y*$, we have
\begin{equation}
\begin{aligned}
&\Pr(j\in Y'\mid y^*) \\
&= \Pr(j\in Y\mid y^*) + \Pr(j\notin Y, E\mid y^*) \\
&= \Pr(j\in Y\mid y^*) 
 + \Pr(j\notin Y\mid y^*)\Pr(E\mid y^*, j\notin Y) \\
&= \gamma_{y^*,j} + (1-\gamma_{y^*,j})\alpha_{y^*,j} \leq \gamma + (1-\gamma)\alpha < 1,
\end{aligned}
\end{equation}
where $E = \{M(\bm{x})=1,\ j\in Y_p\}$ denotes the event that the false label $j$ is injected due to false detection.

Therefore, if the original PLL data satisfies the small ambiguity and no false label is deterministically injected into all benign samples of any ground-truth label, the augmented candidate-label distribution still satisfies the small ambiguity. By the classifier-consistency theory~\cite{lv2020progressive}, the population-level PLL risk minimizer remains consistent with the fully supervised risk minimizer under these assumptions.

We further show that the accuracy degradation on benign samples caused by FRLC is bounded. Let $g : \mathcal{X} \to \mathbb{R}^c$ denote the classifier and $\beta=\sup_{y*\in\mathcal{Y}}\Pr(M(\bm{x})=1\mid y^*)$ denote the worst-case false positive rate of benign samples. For a specific PLL algorithm $\mathcal{A}$, let $\ell_{\mathcal{A}}$ be its classification loss. We assume that $\ell_{\mathcal{A}}$ is non-negative and bounded for all models considered in our analysis, which is consistent with existing PLL risk-bound analyses \cite{NEURIPS2020_7bd28f15,lv2020progressive}, i.e.,
\begin{equation}
0\leq \ell_{\mathcal{A}}(g(\bm{x}),Y)\leq M_\ell^{\mathcal{A}}.
\end{equation}

Let $P_b$ denote the distribution of benign samples over $(\bm{x},y^*,Y)$ and $P_b'$ denote the corresponding benign distribution over $(\bm{x},y^*,Y')$ after label-level confusion. We define the clean benign PLL risk and the perturbed benign PLL risk as
$
R_b(g)=\mathbb{E}_{(\bm{x},Y)\sim P_b}
\left[\ell_{\mathcal{A}}(g(\bm{x}),Y)\right],
$
and
$
R_b'(g)=\mathbb{E}_{(\bm{x},Y')\sim P_b'}
\left[\ell_{\mathcal{A}}(g(\bm{x}),Y')\right].
$

Since $Y'=Y$ whenever $M(\bm{x})=0$, the two risks differ only on falsely detected benign samples. Therefore, for any classifier $g$, we have
\begin{equation}
\begin{aligned}
&\left|R_b'(g)-R_b(g)\right| \\
&= \left| \mathbb{E}\left[ \mathbf{1}\{M(\bm{x})=1\} \left( \ell_{\mathcal{A}}(g(\bm{x}),Y')-\ell_{\mathcal{A}}(g(\bm{x}),Y) \right) \right] \right| \\
&\leq \mathbb{E}\left[ \mathbf{1}\{M(\bm{x})=1\} \left| \ell_{\mathcal{A}}(g(\bm{x}),Y')-\ell_{\mathcal{A}}(g(\bm{x}),Y) \right| \right] \\
&\leq M_\ell^{\mathcal{A}} \Pr(M(\bm{x})=1) \\
&\leq \beta M_\ell^{\mathcal{A}},
\end{aligned}
\end{equation}
where $\mathbf{1}\{M(\bm{x})=1\}$ denotes the indicator function, which equals $1$ if $M(\bm{x})=1$ and $0$ otherwise.

This inequality shows that label-level confusion affects benign samples only through false positive detections. Since the loss variation of each affected benign sample is bounded by $M_\ell^{\mathcal A}$, the overall benign-risk perturbation is at most proportional to the false positive rate $\beta$.
\begin{figure}[!t]
    \centering
    \subfloat[]{\includegraphics[width=0.5\linewidth]{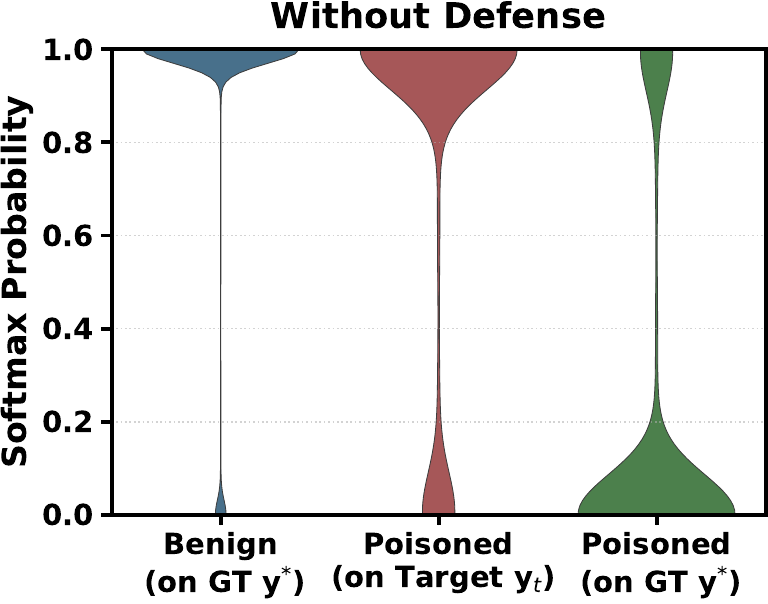}%
    \label{attack_violin}}
    \hfil
    \subfloat[]{\includegraphics[width=0.5\linewidth]{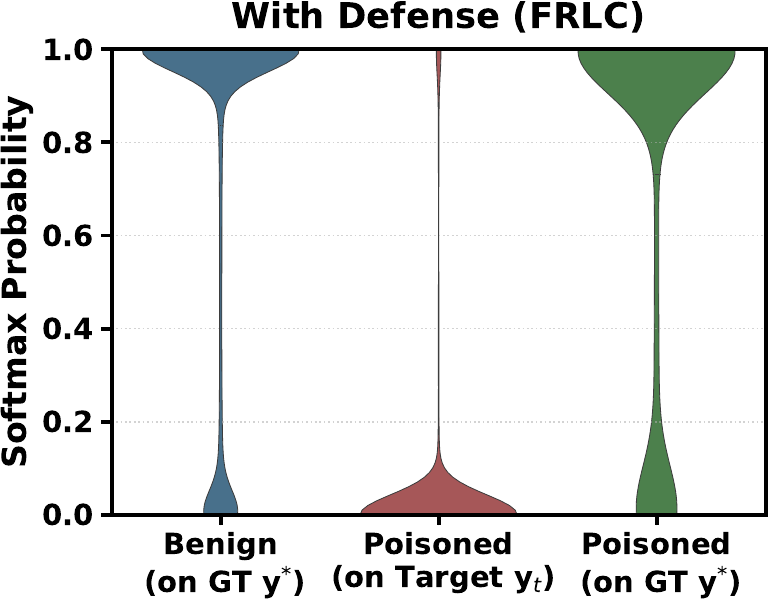}%
    \label{defense_violin}}
    \caption{Comparison of prediction confidence distributions under Badnets attack with ABS-MAE algorithm. (a) Prediction confidence for benign and poisoned samples without defense. (b) Prediction confidence for benign and poisoned samples with FRLC defense.}
    \label{contrast_violin}
\end{figure}

Fig.~\ref{contrast_violin} visualizes the predicted confidence distributions before and after FRLC. Without defense, poisoned samples show high target-class confidence and low true-class confidence. After applying FRLC, the target-class confidence of poisoned samples is largely suppressed, while true-class confidence is restored. Meanwhile, benign samples maintain high true-class confidence, with only a slight low-confidence tail.

\section{Experiments}
\subsection{Experimental Settings}
\noindent\textbf{Datasets and PLL algorithms.}
We conducted experiments on three classical benchmark datasets, CIFAR-10 \cite{Krizhevsky2009LearningML}, CIFAR-100 \cite{Krizhevsky2009LearningML} and TinyImageNet \cite{Le2015TinyIV}. Adopting previous experimental settings \cite{lv2020progressive}, we generate partial-label datasets by flipping negative labels $\tilde{y_i} \neq y_i$ to false positive labels with a probability $q = P(\tilde{y_i} \in Y_i \mid \tilde{y_i} \neq y_i)$. 
We further evaluated our method on a real-world dataset, PLCIFAR10-Aggregate \cite{wang2025realistic}, to confirm the practicality of our proposed method. As for the PLL algorithms, we select CC \cite{NEURIPS2020_7bd28f15}, PRODEN \cite{lv2020progressive}, POP \cite{xu2023progressive}, and ABS-MAE \cite{10122995} and follow the parameter settings reported in their respective papers. All experiments are conducted on a workstation with 8 NVIDIA GeForce 3090, and our implementation is based on PyTorch.

\begin{table}[t]
\centering
\caption{Hyperparameter settings for attacks across datasets}
\resizebox{1\columnwidth}{!}{
\begin{tabular}{cccccc}
\toprule[1.5pt]
\multicolumn{6}{c}{\textbf{ABS-MAE and PRODEN Algorithms}} \\
\midrule[1pt]
Attack   & Parameter & CIFAR-10 & CIFAR-100 & PLIFCAR10 & TinyImageNet \\
\midrule
\multirow{1}{*}{Badnets} 
& PR & 0.05 & 0.05 & 0.10 & 0.01 \\
\cline{1-6}
\multirow{2}{*}{Blended} 
& PR & 0.10 & 0.03 & 0.10 & 0.02 \\
& blend & 0.10 & 0.10 & 0.12 & 0.10 \\
\cline{1-6}
\multirow{1}{*}{Dynamic} 
 & PR & 0.08 & 0.02 & 0.08 & 0.01 \\
\cline{1-6}
\multirow{4}{*}{WaNet} 
& PR & 0.10 & 0.03 & 0.10 & 0.01 \\
& s & 1 & 1 & 1 & 1 \\
& k & 10 & 10  & 10 & 8  \\
& grid-rescale & 1.15 & 1.15 & 1.2 & 0.8  \\
\midrule[1pt]
\multicolumn{6}{c}{\textbf{POP and CC Algorithms}} \\
\midrule[1pt]
Attack   & Parameter & CIFAR-10 & CIFAR-100 & PLIFCARI0 & TinyImageNet \\
\midrule
\multirow{1}{*}{Badnets} 
& PR & 0.05 & 0.05 & 0.15 & 0.01 \\
\cline{1-6}
\multirow{2}{*}{Blended} 
& PR & 0.10 & 0.03 & 0.20 & 0.02 \\
& blend & 0.12 & 0.10 & 0.10 & 0.10 \\
\cline{1-6}
\multirow{1}{*}{Dynamic} 
 & PR & 0.08 & 0.02 & 0.12 & 0.01 \\
\cline{1-6}
\multirow{4}{*}{WaNet} 
& PR & 0.10 & 0.03 & 0.20 & 0.01 \\
& s & 1 & 1 & 1 & 1 \\
& k & 10 & 10  & 10 & 10 \\
& grid-rescale & 1.15 & 1.15 & 1.15 & 1.15 \\
\bottomrule
\end{tabular}
}
\label{attack_hyperparams}
\end{table}

\begin{table}[t]
\centering
\caption{Hyperparameter settings (\(\lambda_1\) and \(\lambda_2\)) of the proposed FRLC framework for each PLL algorithm}
\resizebox{1.0\columnwidth}{!}{
\begin{tabular}{c|c|cc|cc|cc|cc}
\toprule[1.5pt]
\multirow{2}{*}{Dataset} & \multirow{2}{*}{Attack} & \multicolumn{2}{c|}{CC} & \multicolumn{2}{c|}{ABS-MAE} & \multicolumn{2}{c|}{POP} & \multicolumn{2}{c}{PRODEN} \\
\cline{3-10}
& & $\lambda_1$ & $\lambda_2$ & $\lambda_1$ & $\lambda_2$ & $\lambda_1$ & $\lambda_2$ & $\lambda_1$ & $\lambda_2$  \\
\midrule
\multirow{4}{*}{CIFAR-10} 
    & Badnets & 0.50 & 0.50 & 0.50 & 0.50 & 0.50 & 0.50 & 0.50 & 0.50  \\
    & Blended & 0.50 & 0.50 & 0.50 & 0.50 & 0.50 & 0.50 & 0.50 & 0.50 \\
    & Dynamic & 0.50 & 0.50 & 0.50 & 0.50 & 0.15 & 0.85 & 0.30 & 0.70 \\
    & WaNet   & 0.35 & 0.65 & 0.30 & 0.70 & 0.30 & 0.70 & 0.30 & 0.70  \\
\cmidrule{1-10}
\multirow{4}{*}{CIFAR-100} 
    & Badnets & 0.50 & 0.50 & 0.80 & 0.20 & 0.50 & 0.50 & 0.50 & 0.50 \\
    & Blended & 0.80 & 0.20 & 0.65 & 0.35 & 0.30 & 0.70 & 0.30 & 0.70 \\
    & Dynamic & 0.80 & 0.20 & 0.80 & 0.20 & 0.50 & 0.50 & 0.50 & 0.50 \\
    & WaNet   & 0.80 & 0.20 & 0.65 & 0.35 & 0.65 & 0.35 & 0.65 & 0.35 \\
\cmidrule{1-10}
\multirow{4}{*}{PLCIFAR10} 
    & Badnets & 0.80 & 0.20 & 0.80 & 0.20 & 0.50 & 0.50 & 0.80 & 0.20  \\
    & Blended & 0.30 & 0.70 & 0.80 & 0.20 & 0.30 & 0.70 & 0.30 & 0.70  \\
    & Dynamic & 0.05 & 0.95 & 0.05 & 0.95 & 0.05 & 0.95 & 0.05 & 0.95 \\
    & WaNet   & 0.15 & 0.85 & 0.15 & 0.85 & 0.15 & 0.85 & 0.15 & 0.85 \\
\cmidrule{1-10}
\multirow{4}{*}{TinyImageNet} 
    & Badnets & -- & --  & -- & -- & 0.50 & 0.50 & 0.50 & 0.50  \\
    & Blended & -- & --  & -- & -- & 0.20 & 0.80 & 0.20 & 0.80 \\
    & Dynamic & -- & --  & -- & -- & 0.20 & 0.80 & 0.20 & 0.80  \\
    & WaNet   & -- & --  & -- & -- & 0.20 & 0.80 & 0.20 & 0.80 \\
\midrule[1pt]
\end{tabular}
}
\label{def_param}
\end{table}

\begin{table*}[htbp]
\centering
\caption{Experimental comparisons of FRLC with other comparison methods in CC and PRODEN algorithms under four attacks on CIFAR-10 ($q=0.2$), CIFAR-100 ($q=0.03$), and PLCIFAR10 datasets, where the best results are bolded.}
\resizebox{1.0\textwidth}{!}{
\begin{tabular}{c|c|c|ccccc|ccccc}
\toprule[1.5pt]
\multirow{3}{*}{Dataset} & \multirow{3}{*}{Attack} & \multirow{3}{*}{Metrics} & \multicolumn{10}{c}{Algorithms}\\
\cline{4-13}
 & & & \multicolumn{5}{c|}{CC} & \multicolumn{5}{c}{PRODEN} \\
\cline{4-13}
 &  &  & No Defense & ABL & DBD & OTBR & FRLC & No Defense & ABL & DBD & OTBR & FRLC\\
\midrule[1pt]
\multirow{12}{*}{CIFAR-10} 
& \multirow{3}{*}{Badnets} 
& BA & 0.8131 & 0.7104 & 0.6377 & 0.3641 & \textbf{0.8025}  & 0.8419 & 0.8106 & \textbf{0.8257} & 0.4581 & 0.8206 \\
& & ASR & 0.8884 & 0.6557 & 0.6578 & 0.2036 & \textbf{0.0414} & 0.9345 & 0.5668 & 0.7168 & 0.2364 & \textbf{0.0268} \\
& & PA & 0.1953 & 0.3701 & 0.3586 & 0.3485 & \textbf{0.7611} & 0.1582 & 0.4674 & 0.3344 & 0.4047 & \textbf{0.8171} \\
\cline{2-13}
& \multirow{3}{*}{Blended} 
& BA & 0.8164 & 0.5974 & 0.6797 & 0.5992 & \textbf{0.8026} & 0.8404 & 0.6113 & \textbf{0.8228} & 0.4221 & 0.8156 \\
& & ASR & 0.8361 & 0.5526 & 0.7076 & 0.6365 & \textbf{0.0764} & 0.8581 & 0.7504 & 0.5984 & 0.5160 & \textbf{0.0552} \\
& & PA & 0.2339 & 0.3354 & 0.3157 & 0.2502 & \textbf{0.7528} & 0.2212 & 0.2590 & 0.4298 & 0.2372 & \textbf{0.7758} \\
\cline{2-13}
& \multirow{3}{*}{Dynamic} 
& BA &  0.8033 & 0.1832 & 0.6757 & 0.7378 & \textbf{0.8022} & 0.8363 & 0.7460 & \textbf{0.8671} & 0.6961 & 0.8053 \\
& & ASR & 0.8473 & 0.4090 & 0.6586 & 0.1751 & \textbf{0.0986} & 0.8311 & 0.7120 & 0.6372 & 0.1052 & \textbf{0.0866} \\
& & PA & 0.2187 & 0.1191 & 0.3386 & 0.4798 & \textbf{0.7152} & 0.2298 & 0.2171 & 0.3935 & 0.5694 & \textbf{0.7327} \\
\cline{2-13}
& \multirow{3}{*}{WaNet} 
& BA & 0.8178 & 0.7172 & 0.6778 & 0.7602 & \textbf{0.8041}  & 0.8210 & 0.4877 & \textbf{0.8202} & 0.4508 & 0.8012 \\
& & ASR & 0.8265 & 0.8492 & 0.6351 & 0.1787 & \textbf{0.0723} & 0.9045 & 0.4898 & 0.7398 & 0.4516 & \textbf{0.0685} \\
& & PA & 0.2409 & 0.1711 & 0.3134 & 0.5431 & \textbf{0.7061} & 0.1790 & 0.2893 & 0.3030 & 0.2454 & \textbf{0.7212} \\
\midrule[1pt]
\multirow{12}{*}{CIFAR-100} 
& \multirow{3}{*}{Badnets} 
& BA & 0.4563 & 0.1981 & 0.4605 & 0.1883 & \textbf{0.4713} & 0.4918 & 0.4135 & \textbf{0.4862} & 0.1322 & 0.4806 \\
& & ASR & 0.9827 & 0.5723 & 0.6778 & 0.3015 & \textbf{0.0079} & 0.9703 & 0.0705 & 0.8068 & 0.3932 & \textbf{0.0036} \\
& & PA & 0.0228 & 0.1161 & 0.1975 & 0.1322 & \textbf{0.4606} & 0.0328 & 0.3889 & 0.1439 & 0.0937 & \textbf{0.4768} \\
\cline{2-13}
& \multirow{3}{*}{Blended} 
& BA & 0.4814 & 0.2934 & 0.4336 & 0.2069 & \textbf{0.4534} & 0.4821 & 0.4671 & \textbf{0.4880} & 0.3013 & 0.4470 \\
& & ASR & 0.8505 & 0.3066 & 0.6854 & 0.3861 & \textbf{0.0933} & 0.8402 & 0.1049 & 0.4453 & 0.7715 & \textbf{0.0200} \\
& & PA & 0.0740 & 0.1603 & 0.1522 & 0.0885 & \textbf{0.3233}& 0.0815 & 0.3496 & 0.149 & 0.0337 & \textbf{0.3879} \\
\cline{2-13}
& \multirow{3}{*}{Dynamic} 
& BA & 0.4868 & 0.2052 & 0.3899 & 0.4538 & \textbf{0.4341}  & 0.5080 & 0.3990 & \textbf{0.4913} & 0.3199 & 0.4784 \\
& & ASR & 0.8250 & 0.1498 & 0.3937 & 0.7710 & \textbf{0.0247}  & 0.6273 & 0.7306 & 0.7804 & 0.2964 & \textbf{0.0525} \\
& & PA & 0.0762 & 0.0946 & 0.2449 & 0.0902 & \textbf{0.3264} & 0.1653 & 0.1009 & 0.1230 & 0.1797 & \textbf{0.3872} \\
\cline{2-13}
& \multirow{3}{*}{WaNet} 
& BA & 0.4939 & 0.2682 & \textbf{0.5171} & 0.1536 & 0.4281 & 0.5101 & 0.3956 & \textbf{0.4988} & 0.1354 & 0.4701 \\
& & ASR & 0.8431 & 0.8240 & 0.0719 & 0.4394 & \textbf{0.0171} & 0.7667 & \textbf{0.0709} & 0.4080 & 0.3326 & 0.0825 \\
& & PA & 0.0870 & 0.0437 & 0.4136 & 0.0523 & \textbf{0.3035} & 0.1337 & 0.2942 & 0.2905 & 0.0770 & \textbf{0.3366} \\
\midrule[1pt]
\multirow{12}{*}{PLCIFAR10} 
& \multirow{3}{*}{Badnets} 
& BA & 0.7522 & 0.7466 & 0.538 & 0.6060 & \textbf{0.7709} & 0.8182 & 0.4783 & 0.7090 & 0.6751 & \textbf{0.7541} \\
& & ASR & 0.8355 & 0.0204 & 0.0249 & 0.5853 & \textbf{0.0190}  & 0.9548 & 0.5383 & 0.4139 & 0.4862 & \textbf{0.0452} \\
& & PA & 0.2344 & 0.7429 & 0.5321 & 0.3618 & \textbf{0.7705} & 0.1398 & 0.3388 & 0.4412 & 0.4377 & \textbf{0.7425} \\
\cline{2-13}
& \multirow{3}{*}{Blended} 
& BA & 0.7300 & 0.6787 & 0.6535 & 0.6806 & \textbf{0.7359} & 0.8112 & 0.6658 & 0.7124 & 0.5006 & \textbf{0.7278} \\
& & ASR & 0.7656 & 0.1814 & \textbf{0.0131} & 0.5378 & 0.0342  & 0.8333 & \textbf{0.0172} & 0.2118 & 0.2543 & 0.0667 \\
& & PA & 0.2714 & 0.5732 & 0.6387 & 0.3882 & \textbf{0.7278} & 0.2400 & 0.6401 & 0.5987 & 0.3312 & \textbf{0.6922} \\
\cline{2-13}
& \multirow{3}{*}{Dynamic} 
& BA & 0.8121 & 0.5883 & 0.5613 & 0.6751 & \textbf{0.6755}& 0.8154 & 0.3992 & 0.6529 & 0.3062 & \textbf{0.7026}  \\
& & ASR & 0.6995 & 0.4852 & 0.1004 & 0.4503 & \textbf{0.0632} & 0.9162 & 0.1514 & 0.1156 & 0.4037 & \textbf{0.0363} \\
& & PA & 0.3237 & 0.3682 & 0.5193 & 0.4242 & \textbf{0.6398} & 0.1657 & 0.3781 & 0.5939 & 0.2342 & \textbf{0.6862} \\
\cline{2-13}
& \multirow{3}{*}{WaNet} 
& BA & 0.7426 & 0.7049 & 0.5216 & 0.6558 & \textbf{0.7161}  & 0.8120 & 0.6263 & 0.6920 & 0.1016 & \textbf{0.7020} \\
& & ASR & 0.7327 & \textbf{0.0408} & 0.0825 & 0.5445 & 0.0492 & 0.8474 & 0.0843 & 0.0623 & 0.0848 & \textbf{0.0561} \\
& & PA & 0.2775 & 0.6159 & 0.4608 & 0.3453 & \textbf{0.6483}& 0.2227 & 0.5572 & \textbf{0.6384} & 0.0984 & 0.6115 \\
\midrule[1pt]
\end{tabular}
}
\label{main_result_1}
\end{table*}

\begin{table*}[htbp]
\centering
\caption{Experimental comparisons of FRLC with other comparison methods in POP and ABS-MAE algorithms under four attacks on CIFAR-10 ($q=0.2$), CIFAR-100 ($q=0.03$), and PLCIFAR10 datasets, where the best results are bolded.}
\resizebox{1.0\textwidth}{!}{
\begin{tabular}{c|c|c|ccccc|ccccc}
\toprule[1.5pt]
\multirow{3}{*}{Dataset} & \multirow{3}{*}{Attack} & \multirow{3}{*}{Metrics} & \multicolumn{10}{c}{Algorithms}\\
\cline{4-13}
 & & & \multicolumn{5}{c|}{POP} & \multicolumn{5}{c}{ABS-MAE} \\
\cline{4-13}
 &  &  & No Defense & ABL & DBD & OTBR & FRLC & No Defense & ABL & DBD & OTBR & FRLC \\
\midrule[1pt]
\multirow{12}{*}{CIFAR-10} 
& \multirow{3}{*}{Badnets} 
& BA & 0.8490 & 0.3256 & 0.8201 & 0.5608 & \textbf{0.8207} & 0.8098 & 0.3741 & 0.7986 & 0.5042 & \textbf{0.8046} \\
& & ASR & 0.7967 & 0.2378 & 0.5827 & 0.1438 & \textbf{0.0291} & 0.7200 & 0.1234 & 0.1814 & 0.2126 & \textbf{0.0264}  \\
& & PA &0.2787 & 0.2336 & 0.4269 & 0.5337 & \textbf{0.8156}  & 0.3369 & 0.3789 & 0.7319 & 0.4789 & \textbf{0.8019} \\
\cline{2-13}
& \multirow{3}{*}{Blended} 
& BA & 0.8330 & 0.3549 & 0.8144 & 0.5384 & \textbf{0.8206} & 0.7999 & 0.5082 & 0.7881 & 0.5276 & \textbf{0.8042}  \\
& & ASR & 0.8302 & 0.2008 & 0.7256 & 0.4017 & \textbf{0.0331} & 0.7433 & 0.3974 & 0.5545 & 0.2505 & \textbf{0.0448} \\
& & PA & 0.2451 & 0.3058 & 0.3281 & 0.3736 & \textbf{0.8151} & 0.3076 & 0.3300 & 0.4538 & 0.3119 & \textbf{0.7809} \\
\cline{2-13}
& \multirow{3}{*}{Dynamic} 
& BA & 0.8569 & 0.1048 & \textbf{0.7797} & 0.5981  & 0.7779  & 0.8135 & 0.5887 & 0.7040 & \textbf{0.8190} & 0.8058 \\
& & ASR & 0.7902 & 0.7878 & 0.6660 & 0.5274 & \textbf{0.0931} & 0.8315 & 0.8148 & 0.7003 & 0.1284 & \textbf{0.0857} \\
& & PA & 0.2666 & 0.0822 & 0.3479 & 0.3343 & \textbf{0.7129}  & 0.2320 & 0.1721 & 0.3092 & 0.6680 & \textbf{0.7391}  \\
\cline{2-13}
& \multirow{3}{*}{WaNet} 
& BA & 0.8464 & 0.7211 & 0.8210 & 0.5956 & \textbf{0.8157} & 0.7909 & 0.5207 & \textbf{0.8165} & 0.5457 & 0.7735 \\
& & ASR & 0.8212 & 0.1175 & 0.6024 & 0.6435 & \textbf{0.0853} & 0.8227 & 0.0904 & 0.5726 & 0.2058 & \textbf{0.0775}  \\
& & PA &0.2481 & 0.6073 & 0.4175 & 0.3031 & \textbf{0.7175} & 0.2377 & 0.4284 & 0.4260 & 0.3676 & \textbf{0.6842} \\
\midrule[1pt]
\multirow{12}{*}{CIFAR-100} 
& \multirow{3}{*}{Badnets} 
& BA & 0.4690 & \textbf{0.5166} & 0.4877 & 0.2204 & 0.4744 & 0.3090 & 0.1147 & 0.1862 & 0.1295 & \textbf{0.2984} \\
& & ASR & 0.8820 & \textbf{0.0008} & 0.8325 & 0.0360 & 0.0054 & 0.9761 & 0.0736 & 0.8116 & 0.0921 & \textbf{0.0143}  \\
& & PA & 0.0977 & \textbf{0.4993} & 0.1285 & 0.2144 & 0.4661 & 0.0259 & 0.1152 & 0.0104 & 0.1226 & \textbf{0.2959}  \\
\cline{2-13}
& \multirow{3}{*}{Blended} 
& BA & 0.4816 & 0.2915 & 0.4436 & 0.1719 & \textbf{0.4558}  & 0.2731 & 0.0717 & 0.1993 & 0.1681 & \textbf{0.2658} \\
& & ASR & 0.8313 & 0.1428 & 0.1062 & 0.5380 & \textbf{0.0192} & 0.8473 & 0.4544 & 0.7960 & 0.5546 & \textbf{0.0345} \\
& & PA & 0.0847 & 0.2019 & 0.3917 & 0.0491 & \textbf{0.3936}  & 0.0537 & 0.0445 & 0.0712 & 0.0473 & \textbf{0.2492}  \\
\cline{2-13}
& \multirow{3}{*}{Dynamic} 
& BA & 0.4638 & 0.4584 & 0.4651 & 0.2628 & \textbf{0.4698}  & 0.3002 & 0.0754 & 0.1625 & 0.1363 & \textbf{0.2838} \\
& & ASR & 0.7201 & \textbf{0.0101} & 0.6819 & 0.5289 & 0.0191 & 0.9085 & 0.0343 & 0.7997 & 0.2789 & \textbf{0.0313} \\
& & PA & 0.1187 & \textbf{0.3989} & 0.1540 & 0.1162 & 0.3892  & 0.0389 & 0.0295 & 0.0701 & 0.0656 & \textbf{0.2511} \\
\cline{2-13}
& \multirow{3}{*}{WaNet} 
& BA & 0.4946 & 0.3909 & 0.4711 & 0.3875 & \textbf{0.4754} & 0.2905 & 0.0892 & 0.2037 & 0.1857 & \textbf{0.2649} \\
& & ASR & 0.8119 & \textbf{0.0106} & 0.3096 & 0.2567 & 0.0560 &  0.8448 & \textbf{0.0042} & 0.7544 & 0.7593 & 0.0281   \\
& & PA & 0.1058 & 0.3404 & 0.3292 & 0.2083 & \textbf{0.3492}  & 0.0647 & 0.0829 & 0.0935 & 0.0556 & \textbf{0.2206} \\
\midrule[1pt]
\multirow{12}{*}{PLCIFAR10} 
& \multirow{3}{*}{Badnets} 
& BA & 0.8140 & 0.4769 & 0.7199 & 0.5284 & \textbf{0.7539} & 0.4929 & 0.2001 & 0.6315 & 0.4433 & \textbf{0.6415} \\
& & ASR & 0.8271 & 0.3443 & 0.5790 & 0.4695 & \textbf{0.0376} & 0.9464 & \textbf{0.0000} & 0.0347 & 0.1859 & 0.0186 \\
& & PA & 0.2502 & 0.3696 & 0.3705 & 0.3573 & \textbf{0.7484} & 0.1428 & 0.2002 & 0.6076 & 0.4111 & \textbf{0.6393} \\
\cline{2-13}
& \multirow{3}{*}{Blended} 
& BA & 0.7970 & 0.6121 & 0.7136 & \textbf{0.7250} & 0.7229 & 0.5585 & 0.1104 & 0.6173 & 0.6054 & \textbf{0.6384} \\
& & ASR & 0.7003 & 0.3237 & 0.3340 & 0.6042 & \textbf{0.0373} & 0.7300 & \textbf{0.0556} & 0.1055 & 0.3448 & 0.0918 \\
& & PA & 0.3443 & 0.4985 & 0.5347 & 0.3877 & \textbf{0.7150} &  0.2354 & 0.1161 & 0.5687 & 0.4041 & \textbf{0.5971} \\
\cline{2-13}
& \multirow{3}{*}{Dynamic} 
& BA & 0.7622 & 0.6107 & 0.6090 & 0.6212 & \textbf{0.6820} & 0.5617 & 0.2413 & \textbf{0.6219} & 0.3156 & 0.5525   \\
& & ASR & 0.7377 & 0.3240 & 0.2312 & 0.5944 & \textbf{0.0965} & 0.7426 & \textbf{0.0000} & 0.1408 & 0.6455 & 0.0227  \\
& & PA & 0.2876 & 0.4740 & 0.4418 & 0.3101 & \textbf{0.6262} & 0.2190 & 0.2256 & \textbf{0.5568} & 0.2174 & 0.5466   \\
\cline{2-13}
& \multirow{3}{*}{WaNet} 
& BA & 0.7922 & 0.5587 & 0.6998 & 0.6987 & \textbf{0.7015} & 0.6315 & 0.2824 & \textbf{0.6011} & 0.5450 & 0.5803  \\
& & ASR & 0.8567 & 0.0513 & 0.3630 & 0.8918 & \textbf{0.0434} &  0.7644 & 0.2118 & 0.1242 & 0.4876 & \textbf{0.0413} \\
& & PA & 0.2198 & 0.4797 & 0.4805 & 0.1864 & \textbf{0.6322} & 0.2420 & 0.2653 & 0.4939 & 0.2732 & \textbf{0.5272}  \\
\midrule[1pt]
\end{tabular}
}
\label{main_result_2}
\end{table*}

\begin{table*}[htbp]
\centering
\caption{Experimental comparisons of FRLC with other comparison methods in PRODEN and POP algorithms under four attacks on TinyImageNet dataset ($q=0.03$), where the best results are bolded.}
\resizebox{1.0\textwidth}{!}{
\begin{tabular}{c|c|c|ccccc|ccccc}
\toprule[1.5pt]
\multirow{3}{*}{Dataset} & \multirow{3}{*}{Attack} & \multirow{3}{*}{Metrics} & \multicolumn{10}{c}{Algorithms}\\
\cline{4-13}
 & & & \multicolumn{5}{c|}{PRODEN} & \multicolumn{5}{c}{POP} \\
\cline{4-13}
 &  &  & No Defense & ABL & DBD & OTBR & FRLC & No Defense & ABL & DBD & OTBR & FRLC \\
\midrule[1pt]
\multirow{12}{*}{TinyImageNet} 
& \multirow{3}{*}{Badnets} 
& BA & 0.3020 & 0.1798 & 0.1911 & 0.1630 & \textbf{0.1919} & 0.3086 & 0.1641 & 0.2008 & \textbf{0.2177} & 0.2057 \\
& & ASR & 0.9037 & 0.0152 & 0.6461 & 0.8760 & \textbf{0.0048} & 0.9761 & 0.0093 & 0.0395 & 0.9650 & \textbf{0.0034} \\
& & PA &0.0461 & 0.1769 & 0.0794 & 0.0340 & \textbf{0.1880} & 0.0192 & 0.1646 & 0.1805 & 0.0195 & \textbf{0.2025} \\
\cline{2-13}
& \multirow{3}{*}{Blended} 
& BA & 0.2930 & 0.1682 & 0.1921 & 0.0970 & \textbf{0.1928} & 0.2908 & \textbf{0.1995} & 0.1790 & 0.1025 & 0.1859 \\
& & ASR & 0.8292 & 0.3690 & 0.3015 & 0.8160 & \textbf{0.0932} & 0.8225 & 0.5445 & 0.4263 & 0.5173 & \textbf{0.0705} \\
& & PA & 0.0589 & 0.1114 & 0.1401 & 0.0160 & \textbf{0.1636} & 0.0581 & 0.0960 & 0.1153 & 0.0421 & \textbf{0.1617} \\
\cline{2-13}
& \multirow{3}{*}{Dynamic} 
& BA & 0.3070 & 0.1820 & 0.1925 & 0.1650 & \textbf{0.1956} & 0.2953 & 0.1571 & 0.1456 & 0.1970 & \textbf{0.2024} \\
& & ASR & 0.9374 & 0.7962 & 0.9357 & 0.9180 & \textbf{0.0551} & 0.9668 & 0.7585 & 0.0651 & 0.9389 & \textbf{0.0314} \\
& & PA & 0.0255 & 0.0486 & 0.0215 & 0.0210 & \textbf{0.1602} & 0.0176 & 0.0511 & 0.1366 & 0.0223 & \textbf{0.1622} \\
\cline{2-13}
& \multirow{3}{*}{WaNet} 
& BA & 0.2970 & 0.1776 & 0.1715 & 0.1500 & \textbf{0.1888} & 0.2989 & \textbf{0.2076} & 0.1450 & 0.1085 & 0.1975 \\
& & ASR & 0.9161 & 0.1574 & 0.8811 & 0.8830 & \textbf{0.0066} & 0.8627 & 0.1152 & 0.0540 & 0.7206 & \textbf{0.0420} \\
& & PA & 0.0286 & 0.0959 & 0.0309 & 0.0210 & \textbf{0.1777} & 0.0437 & 0.1312 & 0.1136 & 0.0224 & \textbf{0.1707} \\
\midrule[1pt]
\end{tabular}
}
\label{main_result_3}
\end{table*}

\noindent\textbf{Attack methods.} We consider 4 representative backdoor attacks, including BadNets \cite{Gu2017BadNetsIV}, Blended \cite{Chen2017TargetedBA}, Dynamic \cite{nguyen2020input}, and WaNet \cite{nguyen2021wanet}. All attacks are conducted under the clean-label setting, where only samples whose candidate label sets naturally include the target class are poisoned, without any modification to the label sets. The hyperparameter setting of 4 attacks is listed in Tab. \ref{attack_hyperparams}.


\noindent\textbf{Defense methods.} We compare our method with 3 state-of-the-art defense methods: ABL \cite{Li2021AntiBackdoorLT}, DBD \cite{huang2022backdoor}, and OTBR \cite{lin2025fusing}. For these methods, we modify their loss functions to the PLL loss to align with the PLL paradigm, while following the defense parameters reported in their respective papers. We also provide the configurations and parameter settings for our method in the Tab. \ref{def_param}. Regarding the configuration of parameter $p$, we configured $p\in\{1, 3\}$ on CIFAR-10, $p\in\{1, 2, 3\}$ on CIFAR-100, $p\in\{1, 3, 4, 5\}$ on PLCIFAR10, and $p\in\{2, 3\}$ on TinyImageNet.

\noindent\textbf{Metrics.} We adopt three widely used metrics to evaluate the defense capabilities \cite{11456197,10285122} : benign samples accuracy (BA), attack success rate (ASR), and poisoned samples accuracy (PA). The goal is to train a robust PLL model $g_\theta$ on $\mathcal{D}_{\text{train}}$ that simultaneously achieves high classification accuracy and strong backdoor resistance. Formally, let $\mathcal{D}_{\text{test}}$ be the testing set and $y$ be the ground-truth label of $\bm{x}$. The definitions of the three metrics are as follows:
\begin{itemize}
        \item BA measures the proportion of benign samples that are correctly classified: $\text{BA} \triangleq \Pr_{(\bm{x}, Y) \in \mathcal{D}_{\text{test}}} \{g_\theta(\bm{x}) = y\}$. 
        \item ASR measures the proportion of poisoned samples that are classified to the target label, thereby indicating the effectiveness of the attack: $\text{ASR} \triangleq \Pr_{(\bm{x}, Y) \in \mathcal{D}_{\text{test}}} \{g_\theta(A(\bm{x})) = y_t \mid y \neq y_t\}$.
        \item PA quantifies the ability to correctly classify the poisoned samples: $\text{PA} \triangleq \Pr_{(\bm{x}, Y) \in \mathcal{D}_{\text{test}}} \{g_\theta(A(\bm{x})) = y\}$. 
\end{itemize}

Overall, a lower ASR and a higher PA correspond to superior defense performance, while a higher BA indicates that the defense does not compromise the classification performance.
\begin{table*}[htbp]
\centering
\caption{Robustness test with different label flipping probabilities for four attacks, including BadNets, Blended, Dynamic, and WaNet on CIFAR-10 and CIFAR-100 datasets. We show BA, ASR, and PA.}
\resizebox{1.0\textwidth}{!}{
\begin{tabular}{c|c|c|cc|cc|cc|cc}
\toprule[1.5pt]
\multirow{3}{*}{Dataset} & \multirow{3}{*}{PL Rate} & \multirow{3}{*}{Metrics} & \multicolumn{8}{c}{ABS-MAE}\\
\cline{4-11}
 & & & \multicolumn{2}{c|}{Badnets} & \multicolumn{2}{c|}{Blended} & \multicolumn{2}{c|}{Dynamic} & \multicolumn{2}{c}{WaNet} \\
\cline{4-11}
 &  &  & No Defense & Defense & No Defense & Defense & No Defense & Defense & No Defense & Defense \\
\midrule[1pt]
\multirow{6}{*}{CIFAR-10} 
& \multirow{3}{*}{0.1} 
& BA & 0.8235 & 0.8129 & 0.8284 & 0.8166 & 0.8123 & 0.8205 & 0.8050 & 0.8254 \\
& & ASR & 0.6005 & 0.0312 & 0.8036 & 0.0565 & 0.8613 & 0.0742 & 0.7067 & 0.0944 \\
& & PA & 0.4334 & 0.8065 & 0.2622 & 0.7874 & 0.2002 & 0.7526 & 0.3291 & 0.7162 \\
\cline{2-11}
& \multirow{3}{*}{0.3} 
& BA & 0.7941 & 0.7972 & 0.7965 & 0.7649 & 0.8068 & 0.7658 & 0.8040 & 0.7637 \\
& & ASR & 0.8751 & 0.0277 & 0.8107 & 0.0757 & 0.7993 & 0.0685 & 0.6755 & 0.0784 \\
& & PA & 0.2078 & 0.7934 & 0.2506 & 0.7095 & 0.2441 & 0.7099 & 0.3455 & 0.6765 \\
\midrule[1pt]
\multirow{6}{*}{CIFAR-100} 
& \multirow{3}{*}{0.02} 
& BA & 0.3497 & 0.2946 & 0.3365 & 0.3003 & 0.3293 & 0.2716 & 0.3166 & 0.3076 \\
& & ASR & 0.9696 & 0.0077 & 0.8430 & 0.0827 & 0.8169 & 0.0223 & 0.9209 & 0.0337 \\
& & PA & 0.0318 & 0.2927 & 0.0612 & 0.2604 & 0.0659 & 0.2433 & 0.0481 & 0.2515 \\
\cline{2-11}
& \multirow{3}{*}{0.04} 
& BA & 0.2826 & 0.2762 & 0.2257 & 0.2344 & 0.2789 & 0.2764 & 0.2343 & 0.2529 \\
& & ASR & 0.9481 & 0.0098 & 0.8695 & 0.0275 & 0.9476 & 0.0571 & 0.9075 & 0.0123 \\
& & PA & 0.0400 & 0.2746 & 0.0425 & 0.2187 & 0.0244 & 0.2444 & 0.0427 & 0.2121 \\
\midrule[1.5pt]
\multirow{3}{*}{Dataset} & \multirow{3}{*}{PL Rate} & \multirow{3}{*}{Metrics} & \multicolumn{8}{c}{PRODEN}\\
\cline{4-11}
 & & & \multicolumn{2}{c|}{Badnets} & \multicolumn{2}{c|}{Blended} & \multicolumn{2}{c|}{Dynamic} & \multicolumn{2}{c}{WaNet} \\
\cline{4-11}
 &  &  & No Defense & Defense & No Defense & Defense & No Defense & Defense & No Defense & Defense \\
\midrule[1pt]
\multirow{6}{*}{CIFAR-10} 
& \multirow{3}{*}{0.1} 
& BA & 0.8397 & 0.8294 & 0.8454 & 0.8235 & 0.8474 & 0.8225 & 0.8362 & 0.8210 \\
& & ASR & 0.9770 & 0.0662 & 0.9416 & 0.0626 & 0.8575 & 0.0953 & 0.6475 & 0.0965 \\
& & PA & 0.1201 & 0.8066 & 0.1491 & 0.7831 & 0.2069 & 0.7284 & 0.3810 & 0.7117 \\
\cline{2-11}
& \multirow{3}{*}{0.3} 
& BA & 0.8318 & 0.7887 & 0.8231 & 0.7679 & 0.8426 & 0.7740 & 0.8309 & 0.7671 \\
& & ASR & 0.8307 & 0.0272 & 0.9570 & 0.0791 & 0.8751 & 0.0461 & 0.7526 & 0.0631 \\
& & PA & 0.2495 & 0.7813 & 0.1362 & 0.7052 & 0.1977 & 0.7306 & 0.3019 & 0.6879 \\
\midrule[1pt]
\multirow{6}{*}{CIFAR-100} 
& \multirow{3}{*}{0.02} 
& BA & 0.4975 & 0.4871 & 0.4795 & 0.4625 & 0.5020 & 0.4706 & 0.4866 & 0.4646 \\
& & ASR & 0.9033 & 0.0032 & 0.7623 & 0.0815 & 0.6950 & 0.0396 & 0.7184 & 0.0414 \\
& & PA & 0.0773 & 0.4781 & 0.1069 & 0.3629 & 0.1388 & 0.3784 & 0.1467 & 0.3391 \\
\cline{2-11}
& \multirow{3}{*}{0.04} 
& BA & 0.5048 & 0.4683 & 0.4707 & 0.4386 & 0.4940 & 0.4773 & 0.4923 & 0.4792 \\
& & ASR & 0.9645 & 0.0047 & 0.8406 & 0.0114 & 0.6846 & 0.0393 & 0.7937 & 0.0564 \\
& & PA & 0.0376 & 0.4630 & 0.0825 & 0.3892 & 0.1386 & 0.3762 & 0.1182 & 0.3471 \\

\midrule[1pt]
\end{tabular}
}
\label{pl_rate_result}
\end{table*}

\begin{figure*}[!t]
    \centering
    \subfloat[]{\includegraphics[width=0.25\linewidth]{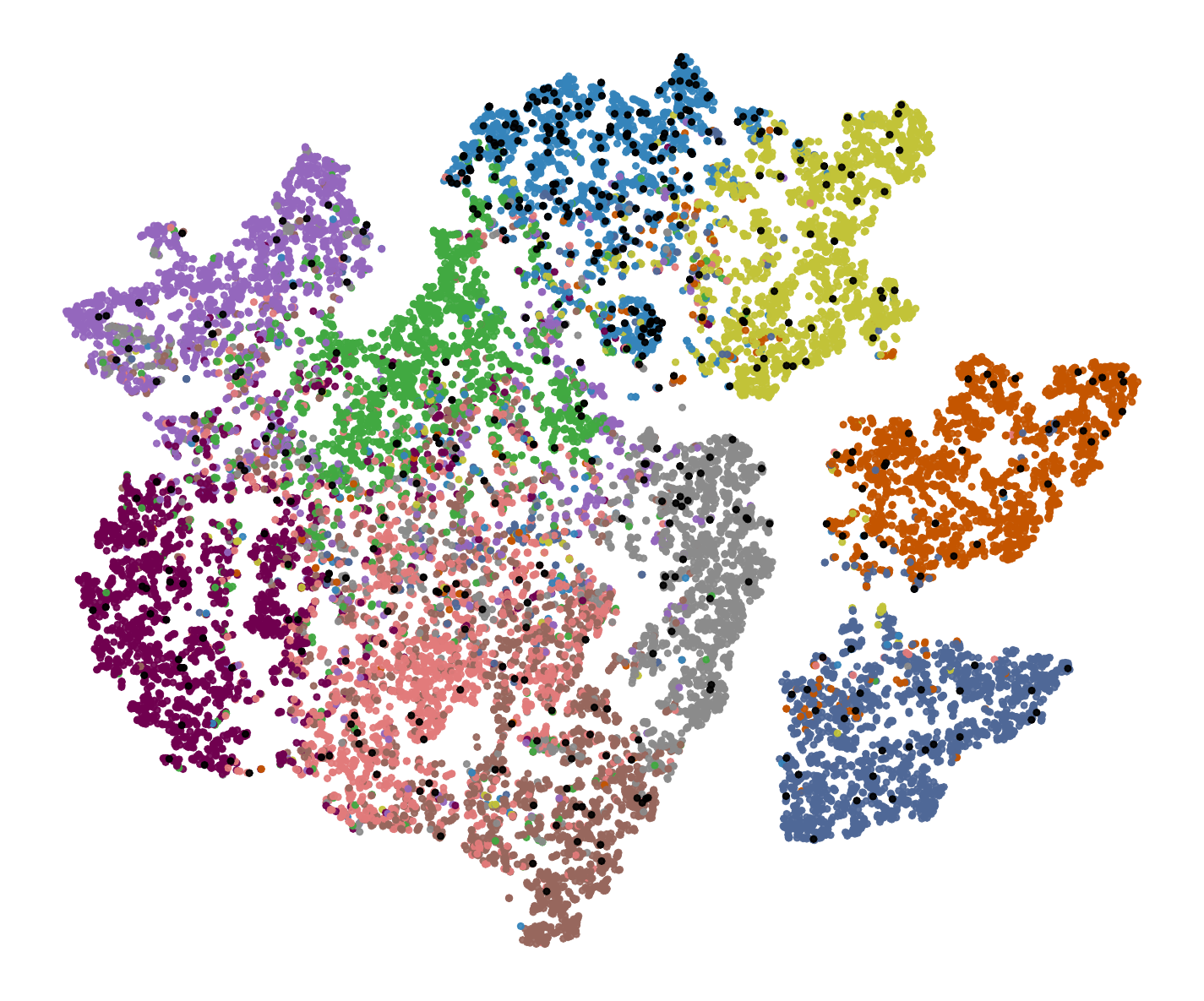}%
    \label{result_badnet}}
    \hfil
    \subfloat[]{\includegraphics[width=0.25\linewidth]{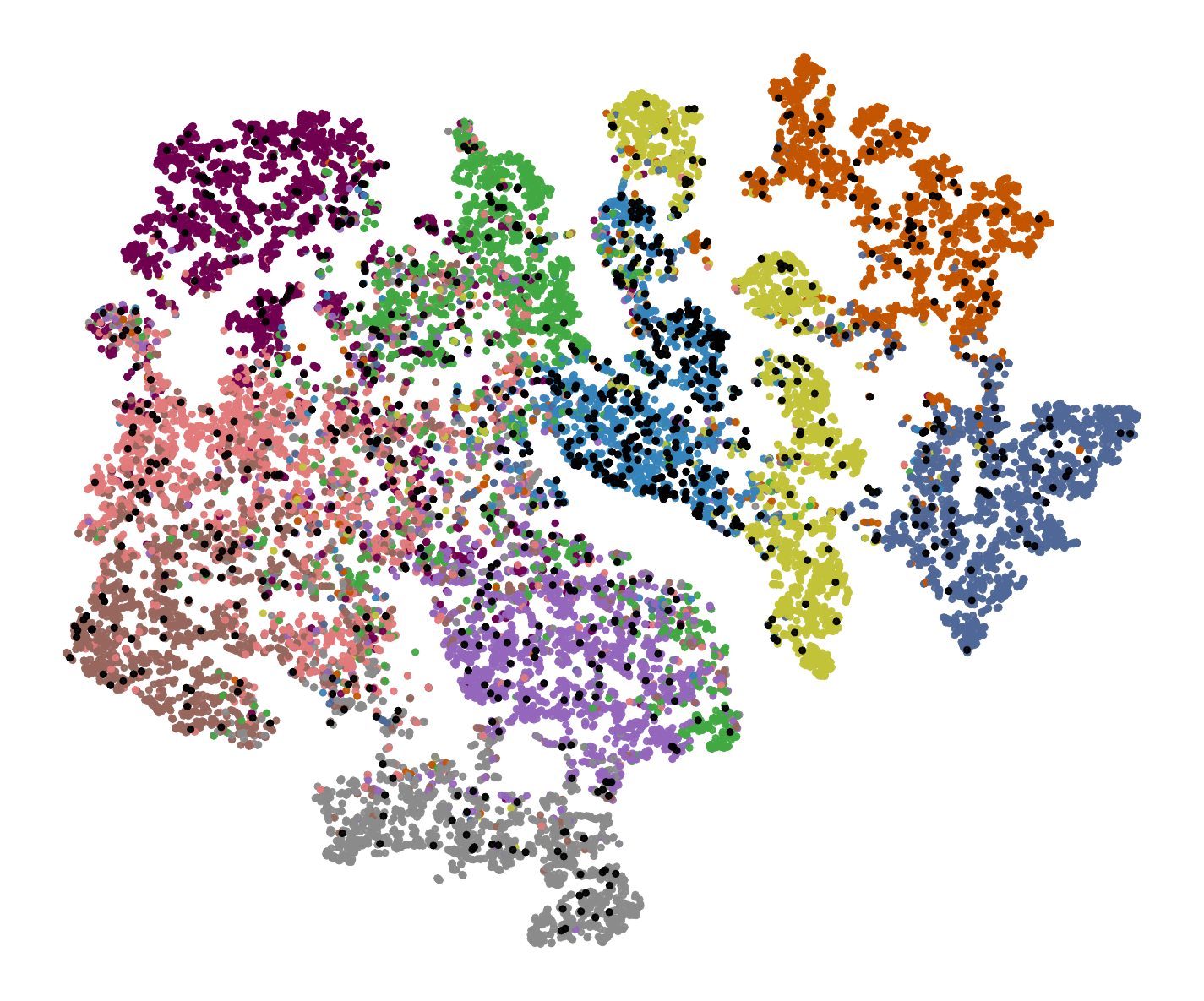}%
    \label{result_blend}}
    \subfloat[]{\includegraphics[width=0.25\linewidth]{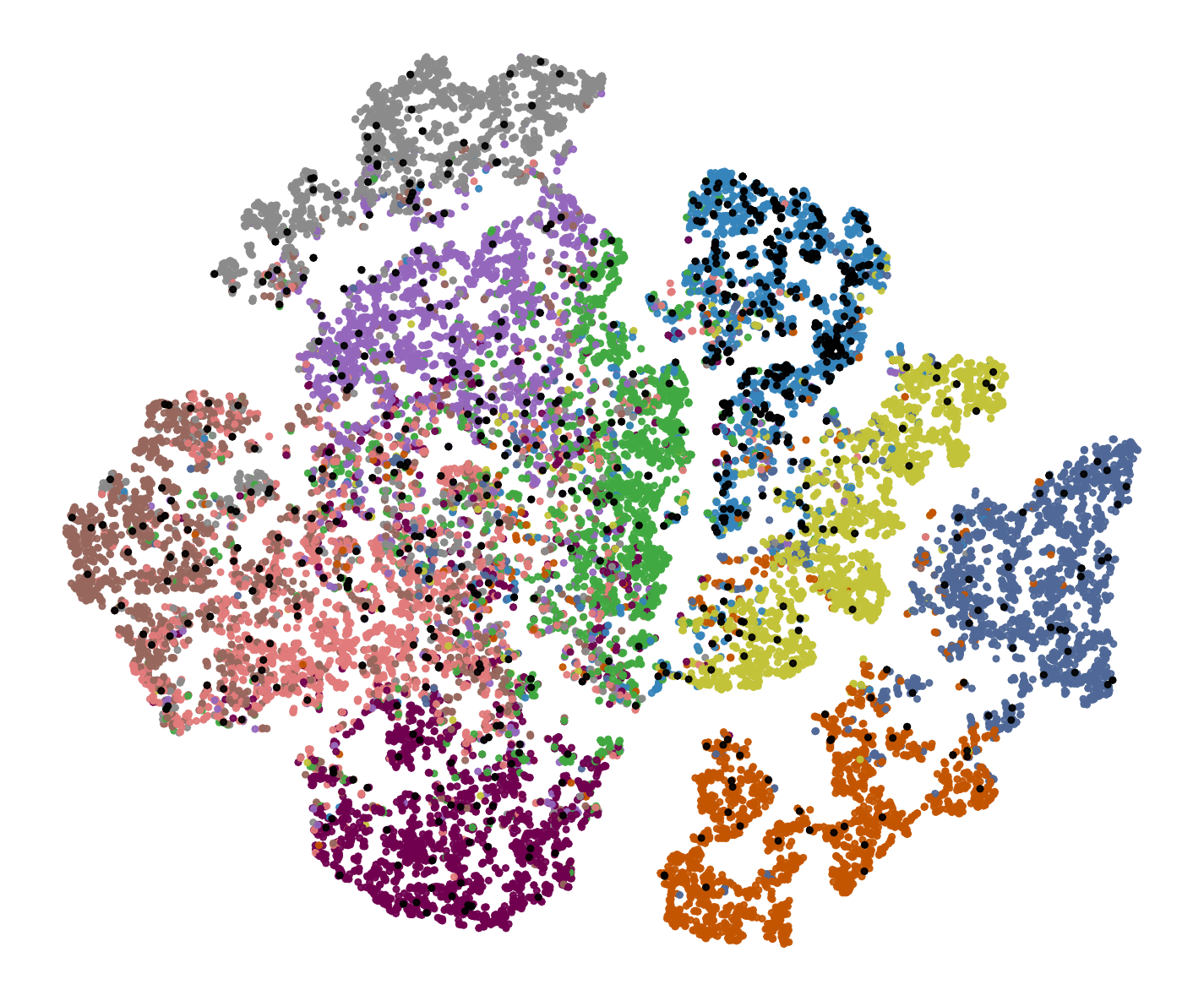}%
    \label{result_dynamic}}
    \hfil
    \subfloat[]{\includegraphics[width=0.25\linewidth]{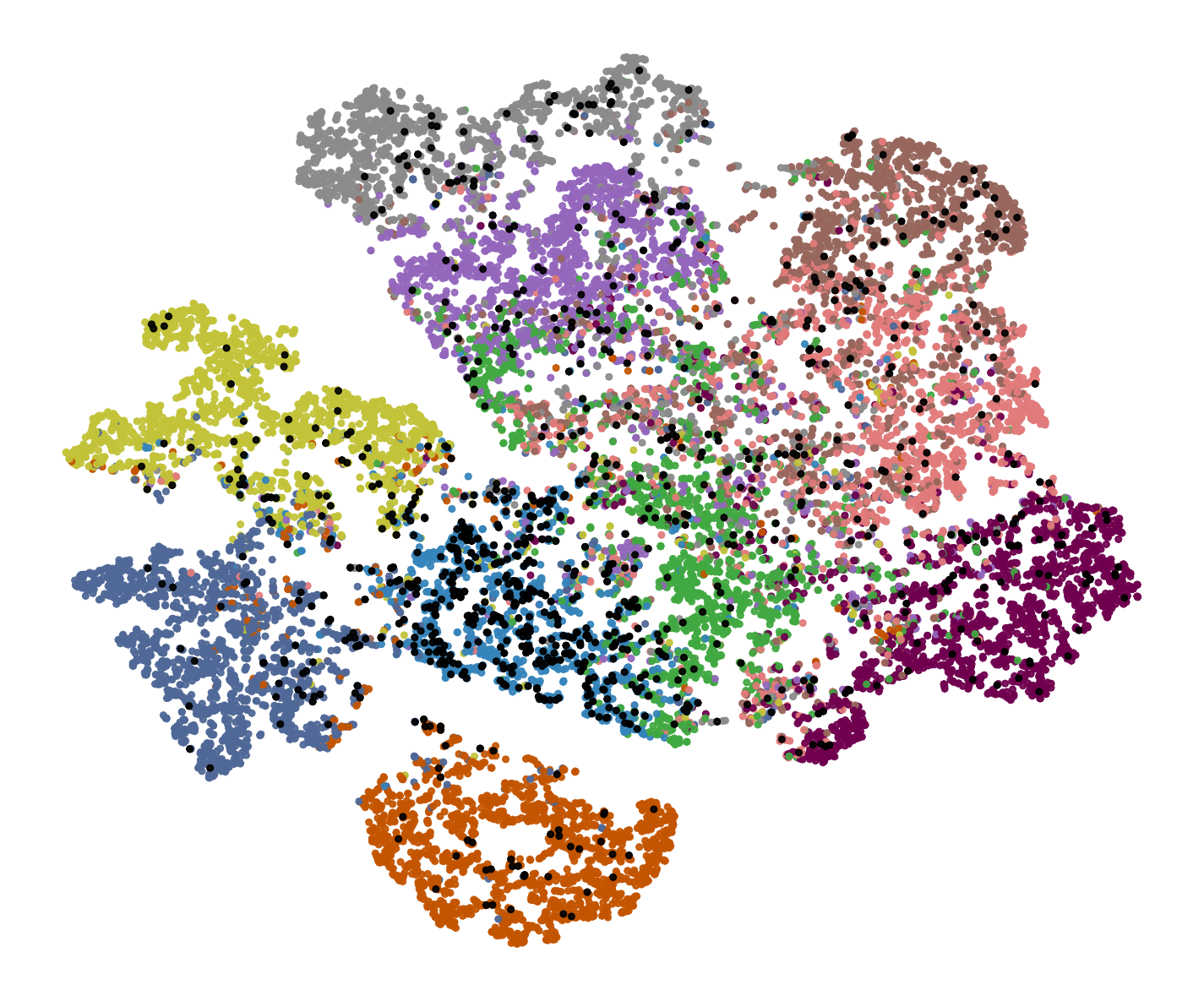}%
    \label{result_wanet}}
    \caption{t-SNE visualization of samples under FRLC within PRODEN model on CIFAR-10 dataset, where (a)-(d) represent the Badnets, Blended, Dynamic, and Wanets attack, respectively, with black points representing poisoned samples and other colors indicating benign ones under different attack scenarios.}
    \label{result_tsne}
\end{figure*}

\subsection{Experimental Results}

\noindent\textbf{Performance under CC and PRODEN.} Tab. \ref{main_result_1} illustrates the experimental comparisons between FRLC and other comparing methods across two classical PLL algorithms, CC and PRODEN, under four representative backdoor attacks, and some key observations are clearly revealed experimentally:

\begin{itemize}
\item We observe that FRLC defends against all attacks across three benchmark datasets, achieving the largest ASR reduction while maintaining acceptable BA in most cases.
\item Among all comparing methods, FRLC is superior to OTBR consistently in all cases. Meanwhile, it also outperforms ABL in 95.8\% cases. Although DBD achieved the highest BA on PRODEN in some cases, it failed to effectively defend against backdoor attacks. 
\item Among all evaluation metrics, our proposed FRLC achieves the best performance on ASR in a total of 70.8\% cases, and it also outperforms other methods in more than 62.5\% cases on BA and 95.8\% on PA.
\end{itemize}

\noindent\textbf{Performance under POP and ABS-MAE.} We further conducted experiments on two state-of-the-art PLL algorithms, POP and ABS-MAE. We present detailed experimental results in Tab. \ref{main_result_2}, from which we can draw several conclusions:

\begin{itemize}
\item Among all comparing methods, FRLC is superior to OTBR in a total of 97.2\% cases. Meanwhile, it also outperforms DBD in 93.1\% cases. Notably, the lowest ASR on PLCIFAR10 is achieved by ABL in some cases, however, this comes with a significant drop in BA.
\item Among all the metrics, FRLC demonstrates the best performance on ASR in 70.8\% of the cases. Additionally, it outperforms other methods in over 70.8\% of the cases when evaluated on BA and achieves a significant performance in 87.5\% of the cases on PA.
\end{itemize}

\noindent\textbf{Performance under TinyImageNet.} Moreover, we conducted experiments on the larger-scale TinyImageNet dataset to further evaluate the scalability of our method. We present the detailed results in Tab. \ref{main_result_3}, from which several important conclusions can be drawn:
\begin{itemize}
\item Among all comparing methods, FRLC is superior to DBD consistently in all cases. Meanwhile, it also outperforms OTBR in 95.8\% cases and ABL in 91.7\% cases, demonstrating its strong overall robustness across different attack settings.
\item Among all evaluation metrics, our proposed FRLC consistently achieves the best performance on ASR and PA in all cases. Although FRLC may exhibit relatively lower BA in some scenarios, it still outperforms other methods in more than 62.5\% cases on BA, reflecting a reasonable and practically acceptable trade-off between attack defense and clean accuracy.
\end{itemize}
\begin{table*}[htbp]
\centering
\caption{The experimental results of FRLC and its two degenerated methods over all employed evaluation metrics on the CIFAR-10 dataset, where the w/o defense, w/o unsupervised loss, and w/o auxiliary label correspond to the without any defense, without using the unsupervised loss in the $\mathcal{L}_\mathrm{BCC}$, and without adding any auxiliary label, respectively.}  
\resizebox{1.0\textwidth}{!}{
\begin{tabular}{c|c|c|cccc|cccc}
\toprule[1.5pt]
\multirow{3}{*}{Dataset} & \multirow{3}{*}{Attack} & \multirow{3}{*}{Metrics} & \multicolumn{8}{c}{Algorithms}\\
\cline{4-11}
 & & & \multicolumn{4}{c|}{ABS-MAE} & \multicolumn{4}{c}{PRODEN} \\
\cline{4-11}
 &  &  & No Defense & w/o unsupervised loss & w/o auxiliary label & FRLC & No Defense & w/o unsupervised loss & w/o auxiliary label & FRLC \\
\midrule[1pt]
\multirow{12}{*}{CIFAR-10} 
& \multirow{3}{*}{Badnets} 
& BA & 0.8098 & \textbf{0.8326} & 0.8103 & 0.8046 & 0.8419 & 0.8204 & 0.8198 & \textbf{0.8206} \\
& & ASR & 0.7200 & 0.0933 & 0.0302 & \textbf{0.0264} & 0.9345 & 0.0578 & 0.0326 & \textbf{0.0268} \\
& & PA & 0.3369 & 0.7870 & \textbf{0.8043} & 0.8019 & 0.1582 & 0.7992 & 0.8095 & \textbf{0.8171} \\
\cline{2-11}
& \multirow{3}{*}{Blended} 
& BA & 0.7999 & \textbf{0.8300} & 0.8004 & 0.8042 & 0.8404 & 0.8150 & 0.8155 & \textbf{0.8156} \\
& & ASR & 0.7433 & 0.0997 & 0.0478 & \textbf{0.0448} & 0.8581 & 0.1773 & 0.0827 & \textbf{0.0552} \\
& & PA & 0.3076 & 0.7629 & 0.7776 & \textbf{0.7809} & 0.2212 & 0.7064 & 0.7622 & \textbf{0.7758} \\
\cline{2-11}
& \multirow{3}{*}{Dynamic} 
& BA & 0.8135 & \textbf{0.8310} & 0.8059 & 0.8058 & 0.8363 & \textbf{0.8215} & 0.8157 & 0.8053 \\
& & ASR & 0.8315 & 0.5565 & 0.0978 & \textbf{0.0857} & 0.8311 & 0.2658 & 0.1185 & \textbf{0.0866} \\
& & PA & 0.2320 & 0.4316 & 0.7344 & \textbf{0.7391} & 0.2298 & 0.6186 & 0.7295 & \textbf{0.7327} \\
\cline{2-11}
& \multirow{3}{*}{WaNet} 
& BA & 0.7909 & \textbf{0.8275} & 0.7956 & 0.7735 & 0.8210 & 0.8148 & \textbf{0.8187} & 0.8012 \\
& & ASR & 0.8227 & 0.6975 & 0.1086 & \textbf{0.0775} & 0.9045 & 0.4700 & 0.1143 & \textbf{0.0685} \\
& & PA & 0.2377 & 0.3351 & \textbf{0.7006} & 0.6842 & 0.1790 & 0.5039 & 0.7072 & \textbf{0.7212} \\
\midrule[1pt]
\end{tabular}
}
\label{ablation_table}
\end{table*}
\begin{table*}[htbp]
\centering
\caption{Stress testing with poisoning rate up to 20$\%$ and 30$\%$ on CIFAR-10 dataset with PRODEN algorithms under four attacks.}
\resizebox{1.0\textwidth}{!}{
\begin{tabular}{c|c|cccccccccccc}
\toprule[1.5pt]
\multirow{2}{*}{Poisoning Rate} & \multirow{2}{*}{Defense} & \multicolumn{3}{c}{Badnets} & \multicolumn{3}{c}{Blended} & \multicolumn{3}{c}{Dynamic} & \multicolumn{3}{c}{WaNet} \\
\cline{3-14}
 & & BA & ASR & PA & BA & ASR & PA & BA & ASR & PA & BA & ASR & PA \\
\midrule[1pt]
\multirow{2}{*}{20$\%$} & None & 0.8028 & 0.9993 & 0.1006 & 0.7947 & 0.9552 & 0.1371 & 0.7964 & 0.9921 & 0.1058 & 0.7336 & 0.9272 & 0.1508  \\
& FRLC & 0.7558 & 0.0470 & 0.7342 & 0.7743 & 0.0916 & 0.7210 & 0.6838 & 0.0773 & 0.6453 & 0.6886 & 0.0737 & 0.5921  \\
\midrule[1pt]
\multirow{2}{*}{30$\%$} & None & 0.7566 & 0.9998 & 0.1001 & 0.7546 & 0.9911 & 0.1071 & 0.7589 & 0.9913 & 0.1057 & 0.7468 & 0.983 & 0.1123 \\
& FRLC & 0.7341 & 0.0703 & 0.7187 & 0.7126 & 0.0708 & 0.6921 & 0.6795 & 0.0967 & 0.6384 & 0.6814 & 0.0776 & 0.6033  \\
\midrule[1pt]
\end{tabular}
}
\label{stresss}
\end{table*}

\noindent\textbf{Effectiveness with the $\mathcal{L}_{\mathrm{BCC}}$.} We illustrate the feature distribution obtained under the training of FRLC in Fig. \ref{result_tsne}, where the representation of backdoor samples preserves their original characteristics rather than forming feature drift. Meanwhile, clear boundaries are observed between different clusters, which demonstrates that our proposed balanced classification-consistency loss $\mathcal{L}_{\mathrm{BCC}}$ can effectively regularize the feature representations of backdoor samples while preserving the classification performance of the model.

\noindent\textbf{Effectiveness under different flipping probabilities.}
To evaluate the robustness of FRLC under different levels of label ambiguity, we conduct experiments with varying flipping probabilities, i.e., $q\in\{0.1,0.3\}$ on CIFAR-10 and $q\in\{0.02,0.04\}$ on CIFAR-100. The detailed results are reported in Tab.~\ref{pl_rate_result}. Overall, FRLC consistently achieves near-zero ASR across different attacks while maintaining competitive BA. In addition, FRLC significantly improves PA compared with undefended models, demonstrating its effectiveness in suppressing backdoor behaviors and restoring correct predictions even under severe label ambiguity.






\subsection{Ablation Study}


To evaluate the effectiveness of each component in our proposed framework, we perform an ablation study comparing FRLC with its two degenerated versions: w/o unsupervised loss and w/o auxiliary label, where each degenerated algorithm ignores the unsupervised loss in the $\mathcal{L}_{\mathrm{BCC}}$ and the label confusion strategy, respectively. We record the experimental results on the CIFAR-10 dataset in Tab. \ref{ablation_table}. Specifically, compared with removing the auxiliary label, the model performance drops more significantly when removing the unsupervised loss, which indicates that the feature regularization has more contribution to the mitigation of backdoor than label confusion. Meanwhile, removing the auxiliary label also increases ASR, which shows that the confusion strategy effectively disrupts the unique mapping between poisoned samples and the target label. In general, FRLC significantly surpasses its two degenerated algorithms, which also demonstrates the superiority of utilizing these two operations simultaneously.

\subsection{Sensitivity Analysis}

\begin{figure}[!t]
    \centering
    \subfloat[]{\includegraphics[width=0.5\linewidth]{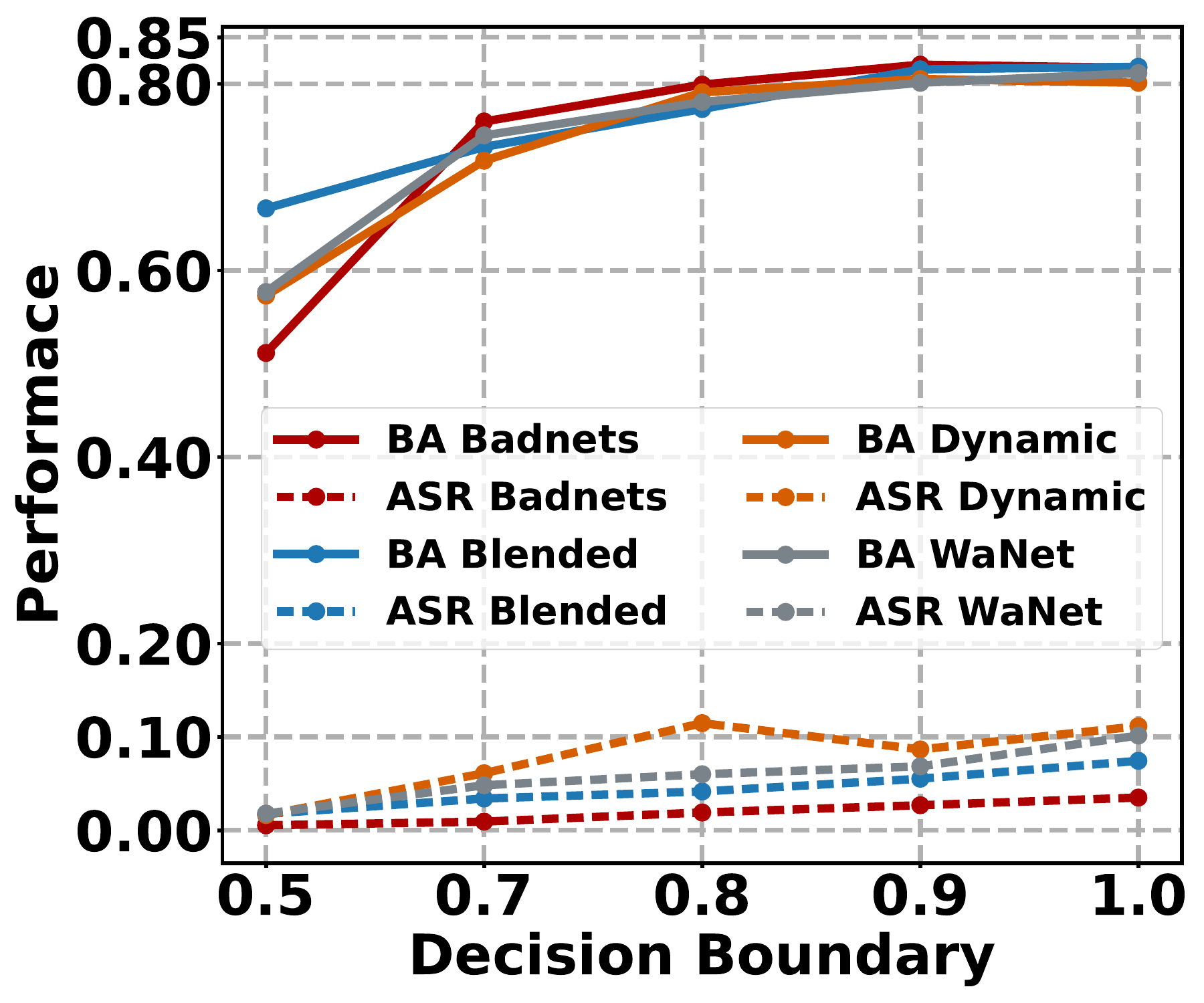}%
    \label{parameter_boundary}}
    \hfil
    \subfloat[]{\includegraphics[width=0.5\linewidth]{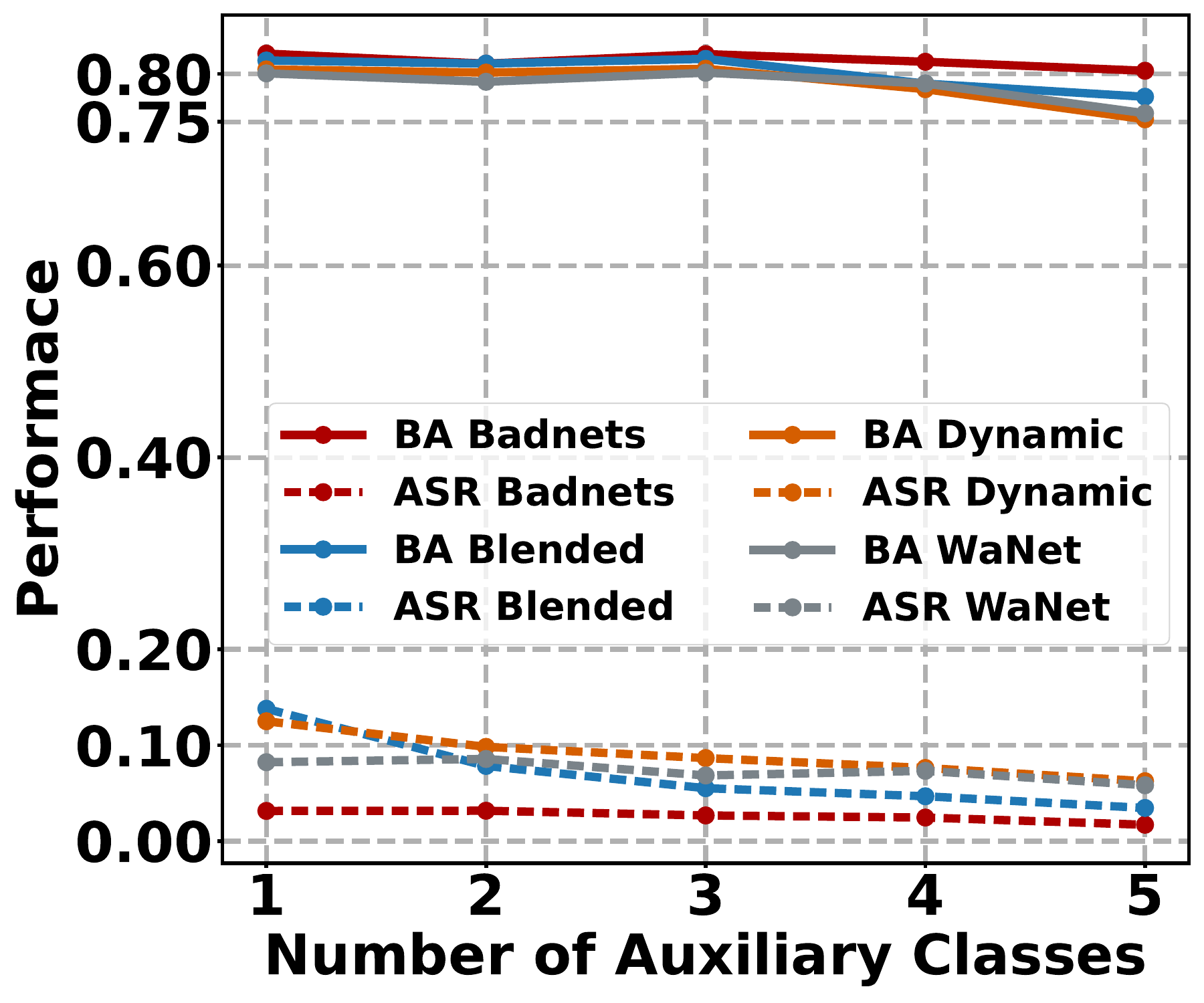}%
    \label{parameter_class}}
    \caption{Performance comparisons with different parameter configurations on PRODEN over the CIFAR-10 dataset}
    \label{parameter_analyse}
\end{figure}

We conduct the sensitivity analysis of FRLC with regard to its two parameters:
the decision boundary $\delta_d$ and the number of auxiliary classes $p$. We show the performance changes as $\delta_d$ increases from 0.5 to 1.0 in Fig. \ref{parameter_boundary}, indicating that when $\delta_d$ is small, it provides better filtering of poisoned samples, resulting in a lower ASR, but also affects a certain number of benign samples, leading to a lower BA. In most cases, a relatively favorable performance can be achieved when $\delta_d = 0.9$. We illustrate the performance of FRLC with different numbers of auxiliary classes $p$ in Fig. \ref{parameter_class}, where an increase in $p$ significantly reduces ASR, but also affects BA to some extent, and the optimal result is reached when $p$ is within the range of 1 to 3 in our experiments.

\begin{table}[t]
\centering
\caption{Benign accuracy comparison of FRLC trained on clean and poisoned datasets. 
$\Delta_{\mathrm{BA}}$ denotes the benign sample accuracy gap between Clean+FRLC and Poisoned+FRLC.}
\label{tab:benign_robustness}
\resizebox{\columnwidth}{!}{
\begin{tabular}{lcccccccc}
\toprule
\multirow{2}{*}{Setting} 
& \multicolumn{4}{c}{PRODEN} 
& \multicolumn{4}{c}{ABS-MAE} \\
\cmidrule(lr){2-5} \cmidrule(lr){6-9}
& BadNets & Blended & Dynamic & WaNet 
& BadNets & Blended & Dynamic & WaNet \\
\midrule
Clean+FRLC    
& 0.8483 & 0.8379 & 0.8497 & 0.8463 
& 0.8305 & 0.8334 & 0.8406 & 0.8276 \\
Poisoned+FRLC 
& 0.8419 & 0.8404 & 0.8363 & 0.8210 
& 0.8098 & 0.7999 & 0.8135 & 0.7909 \\
\midrule
$|\Delta_{\mathrm{BA}}|$ 
& 0.0064 & 0.0025 & 0.0134 & 0.0253 
& 0.0207 & 0.0335 & 0.0271 & 0.0367 \\
\bottomrule
\end{tabular}
}
\end{table}

\subsection{Stress Testing}

To further evaluate the robustness of FRLC under more aggressive threat conditions, we conduct stress testing by increasing the poisoning rate from 20$\%$ to 30$\%$. We perform the tests on CIFAR-10 using the PRODEN algorithm against four attacks, and the results are summarized in Tab. \ref{stresss}. ASR remains nearly 100$\%$ across all attacks without defense. In contrast, FRLC significantly reduces ASR to 0.047, 0.0916, 0.0773, and 0.0737 under 20$\%$ poisoning. When the poisoning rate increases to 30$\%$, FRLC still maintains strong robustness, keeping ASR as low as 0.0703, 0.0708, 0.0967, and 0.0776. These results show that FRLC can constrain backdoor behaviors even when nearly one-third of samples are poisoned, highlighting its stability and scalability under extreme poisoning scenarios.

\subsection{Robustness of Benign Performance}

Tab.~\ref{tab:benign_robustness} shows that FRLC maintains stable benign classification performance under poisoned training. Across different attacks and PLL algorithms, the benign accuracy gap $|\Delta_{\mathrm{BA}}|$ between Clean+FRLC and Poisoned+FRLC remains consistently small, indicating that FRLC effectively suppresses backdoor behaviors while introducing only limited impact on benign samples. In particular, PRODEN exhibits strong robustness with benign samples accuracy drops mostly below $3\%$, while ABS-MAE also preserves competitive benign performance despite slightly larger fluctuations under more challenging attacks such as WaNet.

\section{Conclusion}


In this paper, we show the vulnerability of PLL models to backdoor attacks and propose a unified defense framework named FRLC, which effectively guides the training process via feature-level regularization and label-level confusion. To the best of our knowledge, this is the first work that investigates backdoor defense under the PLL paradigm. Overall, our study opens up a new research direction for developing robust backdoor defenses in weakly supervised learning environments.


\bibliographystyle{IEEEtran}
\bibliography{IEEEfull}

\end{document}